\pdfoutput=1
\documentclass[10pt,twocolumn,letterpaper]{article}

\usepackage[pagenumbers]{cvpr}

\usepackage{cuted}
\usepackage{currfile}
\usepackage{caption}
\usepackage{multirow}
\usepackage{colortbl}
\usepackage{tabularx}
\usepackage{xspace}
\usepackage{algorithm}
\usepackage[noend]{algpseudocode}
\algrenewcommand\algorithmicrequire{\textbf{Input:}}
\algrenewcommand\algorithmicensure{\textbf{Output:}}
\newcommand{\paper}{\textsc{Pantin}\xspace}

\newcommand{\best}[1]{\cellcolor{red!25}\textbf{#1}}
\newcommand{\second}[1]{\cellcolor{orange!25}#1}
\newcommand{\third}[1]{\cellcolor{yellow!28}#1}
\newcommand{\na}{n/a}

\usepackage{microtype}

\usepackage{tikz}
\definecolor{chainA}{HTML}{6FA8FF}
\definecolor{chainB}{HTML}{F0509A}
\definecolor{chainC}{HTML}{FFB366}
\newcommand{\chainabc}{\tikz[baseline=-0.55ex,x=1.45em]{%
  \draw[line width=0.4pt] (0,0) -- (2,0);
  \foreach \x/\n/\c in {0/a/chainA,1/b/chainB,2/c/chainC}
    \node[circle,draw=black,line width=0.3pt,fill=\c!45,inner sep=0pt,minimum size=2.1ex,font=\scriptsize] at (\x,0) {$\n$};}\xspace}
\DeclareRobustCommand{\chainabccap}{\tikz[baseline=-0.55ex,x=1.4em]{%
  \draw[line width=0.35pt] (0,0) -- (2,0);
  \foreach \x/\n/\c in {0/a/chainA,1/b/chainB,2/c/chainC}
    \node[circle,draw=black,line width=0.25pt,fill=\c!45,inner sep=0pt,minimum size=2.1ex,font=\fontsize{6.3pt}{6.3pt}\selectfont] at (\x,0) {$\n$};}\xspace}

\newcommand{\pboxi}[4]{{\setlength{\fboxsep}{0pt}\def\psty{#3}\def\pfac{#4}\colorbox{#1!65}{\makebox[#4\dimexpr 2.8ex\relax][c]{\rule[-#4\dimexpr 0.85ex\relax]{0pt}{#4\dimexpr 2.8ex\relax}#2}}}}
\newcommand{\pplus}{\kern-0.1ex\raisebox{\pfac\dimexpr 0.75ex\relax}{\scalebox{0.5}{$\psty+$}}}
\newcommand{\pbox}[2]{\mathchoice{\pboxi{#1}{#2}{\textstyle}{1}}{\pboxi{#1}{#2}{\textstyle}{1}}{\pboxi{#1}{#2}{\scriptstyle}{0.7}}{\pboxi{#1}{#2}{\scriptscriptstyle}{0.5}}}
\newcommand{\pA}{\smash[t]{\pbox{chainA}{$\psty a$}}}
\newcommand{\pAp}{\smash[t]{\pbox{chainA}{$\psty a$\pplus}}}
\newcommand{\pB}{\smash[t]{\pbox{chainB}{$\psty b$}}}
\newcommand{\pC}{\smash[t]{\pbox{chainC}{$\psty c$}}}
\newcommand{\pg}{\mkern1.5mu}

\definecolor{wGeo}{HTML}{3DBFA8}
\definecolor{wFeat}{HTML}{9D7FEA}
\definecolor{wTwist}{HTML}{C5E05A}
\newcommand{\whl}[2]{{\setlength{\fboxsep}{1.1pt}\colorbox{#1!55}{\rule[-0.45ex]{0pt}{2.35ex}$#2$}}}
\newcommand{\wgeo}{\whl{wGeo}{w_{\text{3D}}}}
\newcommand{\wfeat}{\whl{wFeat}{w_{\text{feat}}}}
\newcommand{\wtwist}{\whl{wTwist}{w_{\text{twist}}}}

\makeatletter
\g@addto@macro\normalsize{%
  \setlength\abovedisplayskip{4pt plus 2pt minus 2pt}%
  \setlength\belowdisplayskip{4pt plus 2pt minus 2pt}%
  \setlength\abovedisplayshortskip{1pt plus 2pt}%
  \setlength\belowdisplayshortskip{3pt plus 2pt minus 1pt}}
\makeatother
\AtBeginDocument{\normalsize}
\newcommand{\tightpara}[1]{\vspace{-2.5mm}\paragraph{#1}}

\definecolor{cvprblue}{rgb}{0.21,0.49,0.74}
\definecolor{pantinprimary}{HTML}{0072B2}
\definecolor{pantinsecondary}{HTML}{D55E00}
\definecolor{pantinfill}{HTML}{E69F00}
\usepackage[breaklinks,colorlinks,allcolors=cvprblue]{hyperref}
\makeatletter\renewcommand{\theHALG@line}{\thealgorithm.\arabic{ALG@line}}\makeatother

\title{\paper: Predicting 3D Articulations From Continuous Representations}

\author{%
  \normalsize\textbf{Louis Martinez}\textsuperscript{1,*} \qquad \textbf{Maks Ovsjanikov}\textsuperscript{2}\\[2pt]
  \normalsize\textsuperscript{1}Lamarck Labs \qquad \textsuperscript{2}LIX, \'Ecole Polytechnique, IP Paris\\[2pt]
  {\small\ttfamily lmartinez@lamarcklabs.com}\\[1pt]
  {\small\url{https://lmartinez2001.github.io/pantin}}%
}

\begin{document}
\maketitle
\begin{strip}
\vspace*{-24pt}
\centering
\includegraphics[width=\linewidth]{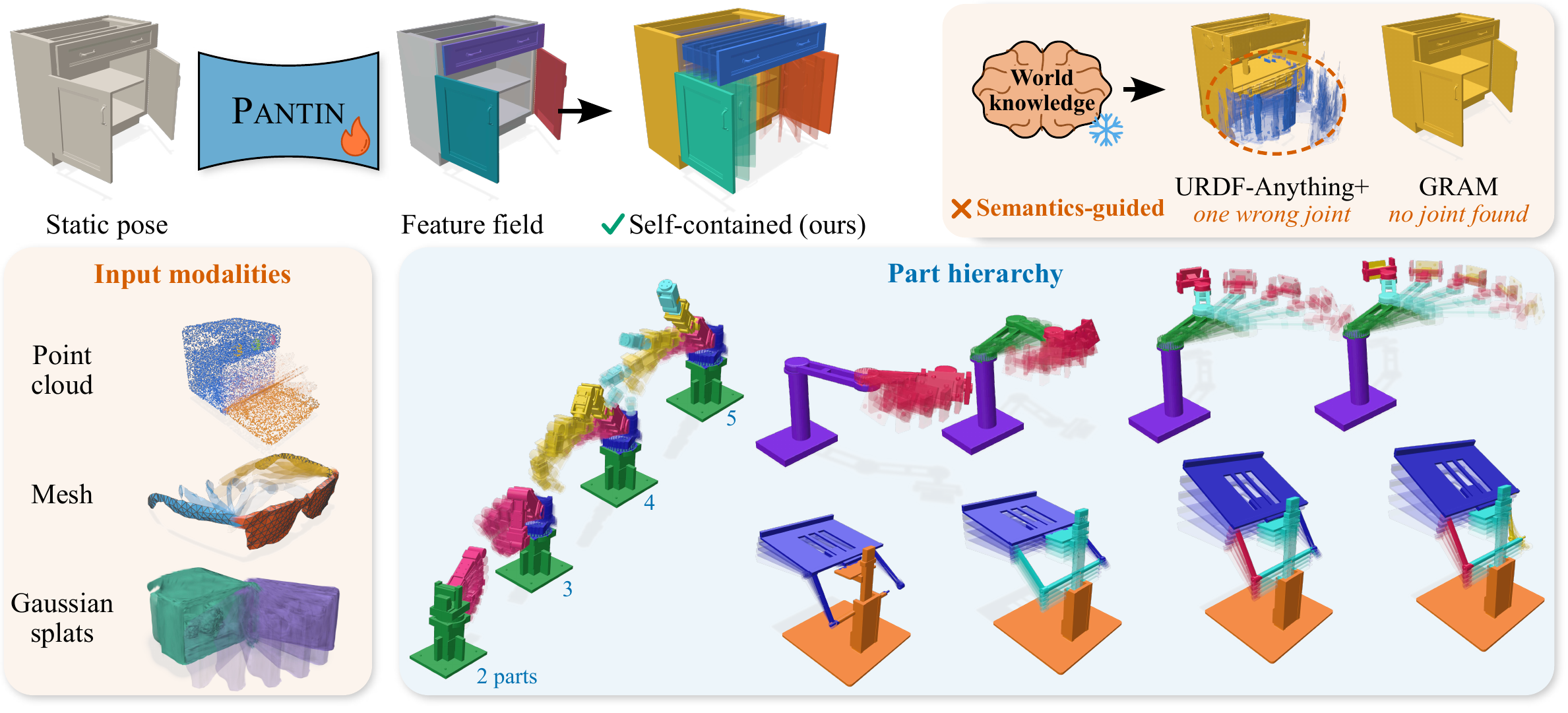}
\captionsetup{hypcap=false}
\captionof{figure}{\paper predicts the kinematic properties of an object from a single static pose. Unlike recent approaches, our method does not rely on external world knowledge (e.g., through Vision Language Models), yet generalizes to other modalities with no further training. Our key insight is to train our model contrastively on two poses of an object. From the structure of the learned feature space, \paper exhibits a hierarchical organization of articulated parts.}
\captionsetup{hypcap=true}
\label{fig:teaser}%
\vspace{-10pt}
\end{strip}

{\renewcommand{\thefootnote}{\fnsymbol{footnote}}\footnotetext[1]{Work done while at LIX.}}
\begin{abstract}
Predicting the kinematics of objects from a single static pose is an ambiguous problem. When it stands still, a closet door may slide or swing. Recent methods resolve this ambiguity with the semantic knowledge of Vision-Language Models (VLMs), which look at the objects through rendered views. In this paper, we ask how much of the articulated structure can be recovered from 3D geometry alone. To address this question, we present Pantin, an encoder that sees motion only during training, through a contrastive objective on two poses of the same object. Two points that move together get similar features, while the features of two parts drift apart with the number of joints between them. At test time, Pantin derives all the kinematic properties of an object from a single static shape. Features are clustered to recover the articulated parts, joints are read from a predicted twist field, and motion limits from a barrier function that can be plotted and inspected. Given the number of parts, Pantin recovers parts more accurately than geometry-only baselines on three benchmarks, and competes with VLM-guided models on this task. On nested moving parts, it captures the kinematic structure more accurately than both. Pantin also generalizes to real-world data such as back-projected Gaussian splats without retraining, and its features split an object into finer parts along its kinematic chain.
\end{abstract}

\section{Introduction}
\label{sec:intro}

Predicting kinematic properties from a single static pose is a fundamental and critical challenge for robotics and digital twin applications. In a  time-dependent setting~\cite{liu2023paris} one can leverage temporal consistency to disambiguate the motion type. In contrast, inferring the degrees of freedom of motion from a single static pose of the object is challenging without further signals. As a result, existing purely geometric approaches largely underperform semantics-based ones, and struggle to generalize beyond the categories seen at training time~\cite{wang2019shape2motion,li2026particulate,qu2026famos}. Recent advances in articulation prediction~\cite{li2026instruct,artykov2026articulation} incorporate semantic information from image encoders and world knowledge of frontier Vision-Language Models (VLMs) to make the model both more robust on seen categories, and more generalizable to unseen ones.
However, these pipelines rely on external VLM queries over 2D rendered views rather than reasoning directly on 3D geometry, making feed-forward geometric representations naturally complementary to semantic priors. 

In this paper, we therefore ask to what extent the kinematic properties of an object can be inferred from its geometric structure alone, without relying on the costly VLMs during training or at test time. Our key insight is that while the geometry of an object \textit{in isolation} does not reveal its kinematic structure, exposing a single-shape encoder during training to \textit{pairs of articulated poses} of the same object leads to features that provide strong cross-category motion understanding from a single static input at test time.

Based on this insight, we propose to frame the prediction of object articulations from static poses \textit{as a feature space learning problem}. To this end, we introduce \paper, a novel feed-forward encoding framework trained in a contrastive manner, from which we derive the kinematic properties of an object. Unlike prior methods that rely on a slot-based representation~\cite{li2026particulate,li2026instruct} (where a ``slot'' captures the properties of one articulation, which limits by design the number of articulations that can be predicted), \paper leverages triplanes as an intermediate representation. By operating on a continuous space, we naturally allow richer representations to emerge from the training objective, rather than relying on a fixed number of slots and specialized tokens within the model. We formulate a training objective that structures the feature space such that it reflects the kinematic structure of an object, while also providing some cues about how it can move. On top of the encoder, we demonstrate that we can derive in an interpretable manner the range of motion for each articulation of movable parts.

Given the number of parts, \paper outperforms geometry-only baselines on part recovery across three benchmarks, competes with VLM-guided models, and \textit{captures nested kinematic chains more accurately than both.}
Beyond quantitative results, \paper adapts remarkably well to real-world scans, even though it is trained on synthetic data. Notably, its parametrization allows it to handle various input modalities (\cref{fig:teaser}) including point clouds, meshes and Gaussian splats with no further changes to the model. We summarize our contributions as follows:
\begin{itemize}
    \item We propose \paper, a feed-forward 3D encoding framework that uses pairwise cross-pose contrastive supervision to train a continuous articulation-informed feature field predicted from a single static shape.
    \item We show that from 3D geometry alone (given the part count), \paper outperforms geometry-only baselines and competes with VLM-guided methods on part recovery across three benchmarks, and surpasses both on nested kinematic structures.
    \item We highlight the emerging properties of the feature space learned by \paper in different downstream applications, such as hierarchical decomposition, cross-pose and cross-category matching, and generalization to real-world assets coming from different modalities.
\end{itemize}

\section{Related work}
\label{sec:related}

\paragraph{Articulated 3D shape modeling.} Recent works have shifted from learning paradigms based solely on the geometry of shapes~\cite{wang2019shape2motion,li2020category,jain2021screwnet,goyal2025geopard,geng2026neurok}, or time consistency when the model is exposed to multiple views~\cite{jiang2022ditto,liu2023paris,weng2024neural,liu2025building,artykov2025sim2art}, to more sophisticated approaches that incorporate semantic information from vision foundation models or frontier VLMs at training or test time~\cite{le2024articulate,qiu2025articulate,wang2025kinematify,xu2026motionanymesh,li2026urdf,wu2026urdf,cao2025physx,wang2026artllm,zhang2026simart,lv2026articutable,zhou2026articraft,li2026instruct,lee2026articulated,li2026uniphysgen,rotondi2026funart}. However, most feed-forward architectures rely on similar components: a modality-specific feature extractor, a slot-based decoder, where each slot is mapped to a specific part of the shape~\cite{li2026particulate,li2026instruct}, and specialized decoding heads for each articulation property. Therefore recent bumps in performance mainly come from the accuracy of the semantic signal along with data scaling~\cite{li2026instruct,iliash2026artiverse,zhou2026articraft}. The main drawback is that they cannot handle more parts than the number of slots. Other methods---relying less on the semantics of frontier models---require multiple observations or states, such as depth sequences~\cite{jain2021screwnet,jiang2022opd}, multi-view images~\cite{liu2023paris,li2026art}, or point clouds~\cite{jiang2022ditto}. 

\tightpara{Feature learning on 3D shapes.} A growing line of work reframes discrete 3D tasks---namely part segmentation~\cite{yang2024sampart3d,ma2025p3,ma20253d}, explicit meshing or convex decomposition---as a continuous feature field learning problem~\cite{liu2025partfield,li2026meshflow,yang2026learning}. Clustering or thresholding the features, along with further post-processing, yields the properties of interest. All those methods are trained with a contrastive objective. Despite using a single input modality at training time, part-level fields~\cite{liu2025partfield,yang2026learning} can be applied to other (but close) modalities at test time. Recent articulation models~\cite{li2026particulate,li2026instruct,qu2026famos,yang2026sketch2arti} leverage features from PartField~\cite{liu2025partfield}. While PartField features actually carry a notion of part, they do not map directly to articulated ones, making this signal useful, yet suboptimal. In contrast, \paper trains the feature field itself so that its features separate articulated parts.

\section{Method}
\label{sec:method}

\begin{figure*}[t]
\centering
\includegraphics[width=\linewidth]{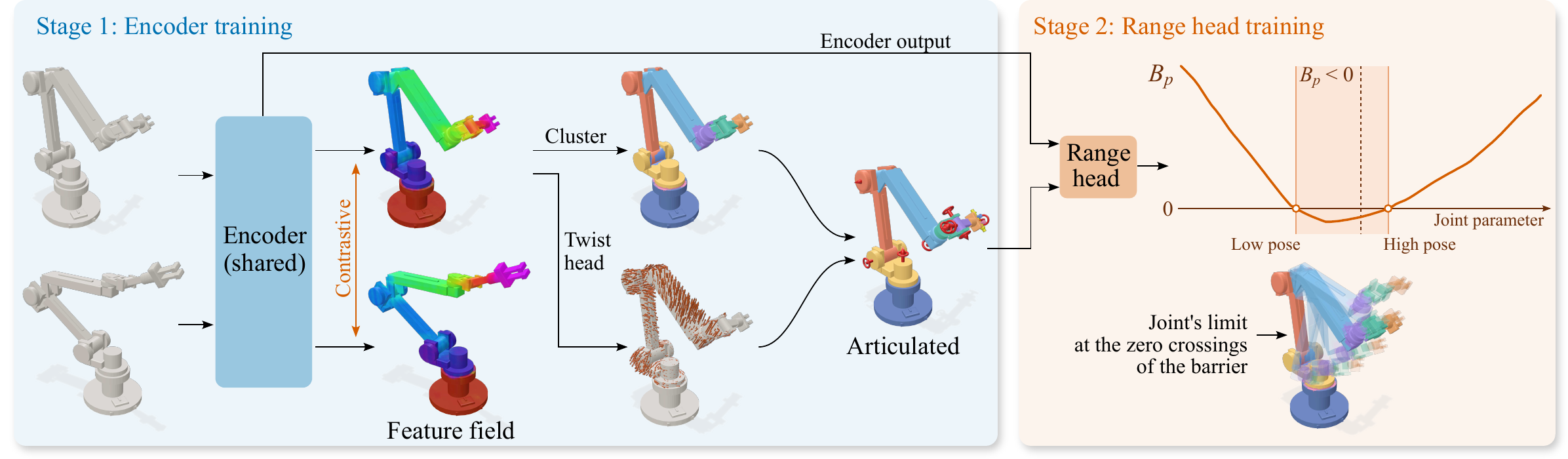}
\caption{\textbf{Training overview.} \paper is trained in two stages. \textit{Stage 1}: Two articulated poses of the same object go through a shared encoder, which predicts a feature field on their surface. Clustering the features gives the parts, and the predicted twist field gives how each point moves. Together they yield the joint axes. \textit{Stage 2}: A range head reads the features of the trained encoder and predicts, for each part, a barrier function whose zero crossings are the lower and upper limits of the motion.}
\label{fig:pipeline}
\vspace{-10pt}
\end{figure*}

Given an input shape $s$ at an unknown articulated pose, \paper predicts where the articulated parts are, how they move and how far they can be moved. We first formally describe the problem and the working hypotheses (\cref{ssec:problem-definition}). \Cref{ssec:triplane-encoder} derives the training objective of the encoder. We then show in \Cref{ssec:deriving-kinematics} how we recover the kinematic properties of a shape from its features. In \Cref{ssec:predicting-range-motion} we finally propose an interpretable parametrization to estimate the motion range.

\subsection{Problem Definition}
\label{ssec:problem-definition}

For clarity, the predicted quantities carry a hat: $\boldsymbol{\hat{\,\cdot\,}}$.

\tightpara{Assumptions.} \paper relies on two core assumptions about the data and task: (1) we have access to a 3D blueprint $\mathcal{S}$ from which we can sample articulated poses $s\sim\mathcal{S}$. (2) At inference time, the target number of articulated parts is an input specified by the end user. Hypothesis (1) is common in other works and straightforward to fulfill, since \paper is trained on synthetic data, mainly in URDF format. While we find hypothesis (2) or some variants in prior work~\cite{li2026instruct,li2026urdf}, recent methods like Particulate~\cite{li2026particulate} infer it (see the Appendix for $K$-free clustering).

\tightpara{Articulation parametrization.} Given a shape for which we have the articulated parts, an articulation can be described by a twist~\cite{murray1994mathematical} $\boldsymbol{\xi}=(\mathbf{v}, \boldsymbol{\omega}) \in \mathbb{R}^6$: three dimensions for the linear velocity $\mathbf{v}$ and three for the angular velocity $\boldsymbol{\omega}$. Under the common assumption that parts are rigid, we can derive a per-point twist, yielding a twist field. We express the twist of every part at the origin $\mathbf{o}$ of the normalized object frame, defined as the center of the bounding box of the object. All the points of a rigid part then share the same twist (see the Appendix), and the points of a fixed part have a zero twist.

Unlike prior methods, which first classify the motion type of each part---prismatic, revolute or fixed---and then regress its parameters~\cite{wang2019shape2motion,jiang2022opd,li2026particulate}, the twist formulation unifies all types of motion---even with higher degrees of freedom---in one continuous target~\cite{jain2021screwnet}. So every point receives a dense supervision of all twist components. In practice, due to the lack of large-scale annotated datasets with higher degrees of freedom, we restrict our method to the same setting as prior work, with revolute, prismatic and fixed joints only. The state of a joint is then a single number $\theta$, an angle or a displacement, bounded by its limits $\theta_{\text{lo}}$ and $\theta_{\text{hi}}$. To treat both types formally in the same way, we measure the motion of a part $p$ from its input state $\theta$ to a state $\theta'$ with the reduced coordinate $u = (\theta' - \theta)/\sigma_p$, where $\sigma_p = \pi$ for a revolute joint, so that $u = 1$ is a half turn, and $\sigma_p$ is the length of one unit of the normalized object frame for a prismatic joint, so that $u = 1$ is a displacement of one unit in that frame. The input pose is always at $u = 0$, and the two limits become $u_{\text{lo}} = (\theta_{\text{lo}} - \theta)/\sigma_p \leq 0$ and $u_{\text{hi}} = (\theta_{\text{hi}} - \theta)/\sigma_p \geq 0$.

\tightpara{Pipeline description.} We sample $N$ surface points with normals from the input shape $s$. \paper encodes this oriented point cloud into a triplane~\cite{chan2022efficient} (\cref{fig:pipeline}, Stage 1). The triplane is then queried at the positions of the $N$ points, producing per-point features $\skew{2}{\hat}{\mathbf{f}}_i \in \mathbb{R}^D$, from which a twist head predicts per-point twists $\skew{3}{\hat}{\boldsymbol{\xi}}_i$. From the features and the twists we derive the kinematic properties of the shape, namely its parts, its kinematic tree and its joint axes (\cref{ssec:deriving-kinematics}). Finally, we reuse the features produced by the encoder, along with the inferred kinematics, to predict the motion range of each joint (\cref{fig:pipeline}, Stage 2; \cref{ssec:predicting-range-motion}).

\subsection{Training Objective}
\label{ssec:triplane-encoder}

\begin{figure}[!htbp]
\centering
\includegraphics[width=\linewidth]{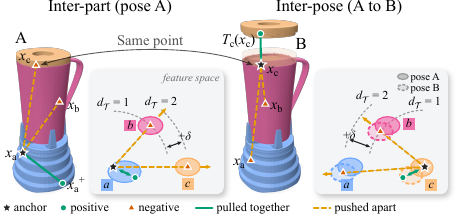}
\caption{\textbf{Action of contrastive loss terms.} The blender's kinematic tree is \chainabccap. \textit{Left}: The inter-part term structures the feature space so that two parts are spaced by a margin $+\delta$. \textit{Right}: When another pose of the same object is encoded, the resulting features should lie next to the ones of the first pose.}
\label{fig:contrastive-losses}
\vspace{-10pt}
\end{figure}

For the feature space to accurately reflect the structure of the input shape, we formulate the three following properties: (1) features from the same part must be close to each other, and those from different parts, far apart, (2) the distance between features should reflect their kinematic distance, (3) features of the same part \textit{in two different poses} must be close as well, while ensuring that two features from two different parts must remain far from each other. The latter comes from the observation that, to learn general features that are not tied to specific categories, the model ultimately needs to see motion cues (\cref{ssec:additional-properties,ssec:ablations}). We choose to set that stage at training time, so at inference, a single pose is enough for \paper to output accurate predictions.  These properties are illustrated in \Cref{fig:contrastive-losses}.

\tightpara{Kinematic tree distance.} For the further derivations, we define the \textit{kinematic tree distance} $d_\mathcal{T}(p, q)$ between parts $p$ and $q$ as the number of joints---excluding fixed joints---on the path joining them in the kinematic tree $\mathcal{T}$. Note that $d_\mathcal{T}$ depends only on the topology of the object.

\tightpara{Inter-part loss.} Properties (1) and (2) are covered by a single loss term, defined between the parts within a pose. Formally, let us assume that $s$ has three parts $a, b$ and $c$ with kinematic tree $\mathcal{T}_s$: \chainabc, and let $(x_a, x_a^{+})\in a, x_b \in b, x_c\in c$ be four points belonging to each part. The inter-part contrastive loss, built on InfoNCE~\cite{oord2018representation}, is defined as:

\begin{equation}
\begin{split}
\ell_{\pA} = -\frac{1}{2} \Big[ &\log \frac{e^{s_{\pA\pg\pAp}}}{e^{s_{\pA\pg\pAp}} + e^{s_{\pA\pg\pB} + \delta_{\pA\pg\pB}} + e^{s_{\pA\pg\pC} + \delta_{\pA\pg\pC}}} \\
+ &\log \frac{e^{s_{\pA\pg\pAp}}}{e^{s_{\pA\pg\pAp}} + e^{s_{\pAp\pg\pB} + \delta_{\pA\pg\pB}} + e^{s_{\pAp\pg\pC} + \delta_{\pA\pg\pC}}} \Big],
\end{split}
\label{eq:inter-part}
\end{equation}
where $s_{pq} = \langle \skew{2}{\hat}{\mathbf{f}}(x_p), \skew{2}{\hat}{\mathbf{f}}(x_q) \rangle / \tau$ is the scaled cosine similarity of the $\ell_2$-normalized features of two points, and
\begin{equation}
\delta_{pq} = \frac{\alpha}{\tau} \max\!\big(d_\mathcal{T}(p, q) - 1,\, 0\big)
\label{eq:tree-margin}
\end{equation}
is a margin that grows with the kinematic tree distance between the parts $p$ and $q$. Here $\delta_{ab} = 0$ since $d_\mathcal{T}(a, b) = 1$, and $\delta_{ac} = \alpha / \tau$ since $d_\mathcal{T}(a, c) = 2$. Therefore, $c$ is pushed further away from $a$ than $b$ is (\cref{fig:contrastive-losses}, \textit{left}). The second term is the same contrast seen from the positive $x_a^{+}$, which makes the loss symmetric. Defining $\ell_b$ and $\ell_c$ in the same way with anchors in $b$ and $c$, the inter-part loss is the average $\mathcal{L}_{\text{inter-part}} = \frac{1}{3} ( \ell_{\pA} + \ell_{\pB} + \ell_{\pC} )$. In practice, each anchor is contrasted with $K_{\text{neg}}$ negatives drawn from all the other parts, each with its own margin, and $\mathcal{L}_{\text{inter-part}}$ averages over the anchors sampled in a pose.

\tightpara{Inter-pose loss.} To tackle Property (3), we define the inter-pose term $\mathcal{L}_{\text{inter-pose}}$ similarly to \Cref{eq:inter-part}. This time, the anchor $x_a$ is taken in a first pose $A$ and both the positive and the negatives are taken in a second pose $B$ of the same object. The positive is the same surface point after articulation, $x_a^{+} = T_a(x_a)$, where $T_a$ is the rigid motion of part $a$ between the two poses, and the negatives are drawn from the other parts (\cref{fig:contrastive-losses}, \textit{right}).

\tightpara{Pose code.} By definition, the inter-pose loss encourages features of a part to be the same in every pose. While we seek this property to ensure consistency across poses, the features then lose track of where the joint of a part currently sits in its range. Yet this is needed to tell how far a part can still move (\cref{ssec:predicting-range-motion}). For example, a closed door can only open, whereas a half-open one can go both ways. We therefore store the joint state along with the features. Each point gets a pose code vector $\hat{\mathbf{c}}_i \in \mathbb{R}^{2M}$, also read from the triplane but left out of the contrastive terms. Let $t_i = (\theta - \theta_{\text{lo}})/\sigma_p$ be the travel of the joint of point $i$ from its lower limit $\theta_{\text{lo}}$ to its current state $\theta$ (that is, $t_i = -u_{\text{lo}}$). The target of the pose code is a Fourier encoding $E(t_i)$ of this travel, with $M$ frequencies. The pose code is trained with two terms: $\mathcal{L}_{\text{abs}}$ pins the code to its target in both poses of a training pair, and $\mathcal{L}_{\text{rel}}$ links the codes of the two poses through the motion between them. Both are detailed in the Appendix, and the pose code is ablated in \Cref{tab:ablations}.

\tightpara{Twist prediction.} For now, the features tell which points move together, but not how they move. A twist head therefore takes the full triplane output $(\skew{2}{\hat}{\mathbf{f}}_i, \hat{\mathbf{c}}_i)$ of each point as input and predicts the origin-reduced twist $\skew{3}{\hat}{\boldsymbol{\xi}}_i = (\hat{\mathbf{v}}_i, \skew{1}{\hat}{\boldsymbol{\omega}}_i)$ of the joint that moves it (\cref{ssec:problem-definition}), that is the joint of its own part and not those of its ancestors in the kinematic tree. It is supervised with a smooth-$\ell_1$ loss:
\begin{equation}
\mathcal{L}_{\textrm{twist}} = \frac{1}{6N} \sum_{i=1}^{N} \sum_{j=1}^{6} \mathrm{smooth}\text{-}\ell_1\big(\skew{3}{\hat}{\xi}_{ij} - \xi_{ij}\big),
\label{eq:twist}
\end{equation}
where $\boldsymbol{\xi}_i$ is the true twist of the part of point $i$. We find this loss to give more accurate axes than a squared error.

\tightpara{Training objective.} The encoder and the twist head are trained together, on pairs of poses of the same object (\cref{fig:pipeline}, Stage 1). The full loss is:
\begin{equation}
\begin{split}
\mathcal{L} = {} & \mathcal{L}_{\text{inter-part}} + \mathcal{L}_{\text{inter-pose}} + \lambda_{\text{twist}} \, \mathcal{L}_{\text{twist}} \\
& + \lambda_{\text{abs}} \, \mathcal{L}_{\text{abs}} + \lambda_{\text{rel}} \, \mathcal{L}_{\text{rel}}.
\end{split}
\label{eq:encoder-loss}
\end{equation}
The range head is trained afterwards, in a second stage (\cref{fig:pipeline}, Stage 2), described in \Cref{ssec:predicting-range-motion}.

\subsection{Deriving Kinematics from the Feature Space}
\label{ssec:deriving-kinematics}

\begin{figure}[!htbp]
\centering
\includegraphics[width=\linewidth]{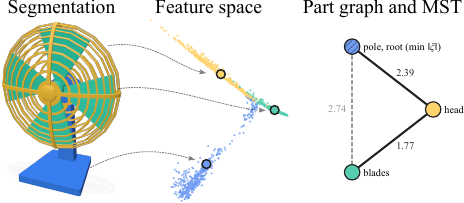}
\caption{\textbf{Kinematic tree prediction.} \paper derives the kinematic tree of an object from the structure of its feature space.}
\label{fig:tree-recovery}
\vspace{-10pt}
\end{figure}

We now need to bridge the gap between the continuous feature space and the discrete kinematic properties of an object (\cref{fig:tree-recovery}). Given the number of parts $K$, we cluster $\{\skew{2}{\hat}{\mathbf{f}}_i\}_{i=1}^N$ with spherical $k$-means and refine labels on the input mesh (component voting, static absorption, connectivity). The static part has near-zero twists; moving joints are fit to per-part twists, aligning axes to canonical directions and using surrounding normals for weak-twist parts. A part is revolute when $\skew{1}{\hat}{\boldsymbol{\omega}}$ dominates (axis direction from $\skew{1}{\hat}{\boldsymbol{\omega}}$, position by per-point vote) and prismatic otherwise (along $\hat{\mathbf{v}}$). We recover the kinematic tree $\mathcal{T}$ as the minimum spanning tree of a complete graph over the parts, with edges weighted by centroid distance, mean-feature distance, and mean-twist misalignment (see the Appendix).

\subsection{Motion Range Estimation}
\label{ssec:predicting-range-motion}

\begin{figure}[t]
\centering
\includegraphics[width=\linewidth]{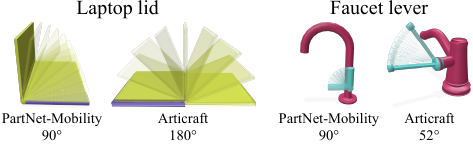}
\caption{\textbf{Inconsistent range annotations.} Both PartNet-Mobility and Articraft are used for training \paper, and share common categories. Yet their annotation rules for similar objects differ.}
\label{fig:laptops}
\vspace{-10pt}
\end{figure}

\begin{figure}[t]
\centering
\includegraphics[width=\linewidth]{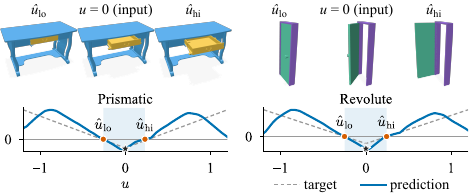}
\caption{\textbf{Motion range from the barrier.} For a given input pose ($u = 0$),  the barrier function encodes by how much the part can move to reach its limits. Prismatic and revolute joints are treated the same way.}
\label{fig:barrier}
\vspace{-15pt}
\end{figure}

Motion limits are learned from the annotations of the training set. Recent methods, including \paper, train on a mix of datasets. Yet these datasets follow different annotation conventions, even for the categories they share (\cref{fig:laptops}). With conflicting annotations, a regressor tends to learn the limits its training data gives to each category rather than read them from the shape. On a shape whose category was never seen during training, it has little to rely on, yet it still outputs two numbers. Nothing shows whether these numbers can be trusted. To make this visible, we predict a function over the whole motion, which can be plotted to see where the model places the limits (\cref{fig:barrier}).

\tightpara{Barrier formulation.} Instead of regressing the two limits of the motion, we want a function that tells, for any value of the reduced coordinate $u$ of a movable part (\cref{ssec:problem-definition}), whether the part is still in an allowed position. We use the signed distance from $u$ to the allowed interval $[u_{\text{lo}}, u_{\text{hi}}]$:
\begin{equation}
d(u) = \max\big(u_{\text{lo}} - u,\; u - u_{\text{hi}}\big).
\label{eq:barrier-target}
\end{equation}
It is negative when the part is between its two limits, zero exactly at a limit, and positive when the part is out of the valid range. The limits are therefore the two points where $d$ crosses zero (\cref{fig:barrier}). A small \textit{barrier} network $B$ learns to predict this function from a representation of the moved part.

\tightpara{Moving in the latent space.} To evaluate the barrier at $u \neq 0$, we need a representation of the part after it has moved. Since the twist is predicted, we could move the points of the part and encode the resulting shape, but this takes one pass of the encoder for every part and every value of $u$. Instead, we encode the input once and move the part in the latent space. Each point $i$ gets a latent $\hat{z}_i = h(\skew{2}{\hat}{\mathbf{f}}_i, \hat{\mathbf{c}}_i)$ from its feature $\skew{2}{\hat}{\mathbf{f}}_i$ and its pose code $\hat{\mathbf{c}}_i$ (\cref{ssec:triplane-encoder}), which tells where the joint currently sits in its range. We then let this latent follow the motion given by the predicted twist $\skew{3}{\hat}{\boldsymbol{\xi}}_i$:
\begin{equation}
\frac{d\hat{z}_i(u)}{du} = \phi\big(\hat{z}_i(u), \skew{3}{\hat}{\boldsymbol{\xi}}_i\big), \qquad \hat{z}_i(0) = \hat{z}_i,
\label{eq:latent-flow}
\end{equation}
where $\phi$ is a small network, as in neural ODEs~\cite{chen2018neural}. Following this flow up to $u$ by numerical integration gives $\hat{z}_i(u)$, which stands for point $i$ once its part has moved by $u$, and from which the barrier predicts the distance, $B\big(\hat{z}_i(u)\big) \approx d(u)$.

\tightpara{Training.} At training time, the true limits are known, and we supervise the barrier in two ways. First, it must be zero at the two limits. Second, it must match $d(u)$ at a few values of $u$. We choose the input pose $u=0$, two random values between the limits, and two random values beyond them. The values beyond the limits force the barrier to become positive, so that it actually crosses zero. With $\hat{g}(u) = B\big(\hat{z}(u)\big)$ and $\mathcal{U}$ the sampled values, the barrier is supervised with:
\begin{equation}
\medmuskip=2mu \thickmuskip=3mu
\mathcal{L}_{\text{range}} = \underbrace{\hat{g}(u_{\text{lo}})^2 + \hat{g}(u_{\text{hi}})^2\vphantom{\sum_{u \in \mathcal{U}}}}_{\text{limits}} + \underbrace{\tfrac{1}{|\mathcal{U}|}\!\sum_{u \in \mathcal{U}} \big(\hat{g}(u) - d(u)\big)^2}_{\text{shape of } d} .
\label{eq:range-loss}
\end{equation}
We apply $\mathcal{L}_{\text{range}}$ to every movable point and to every movable part. For a part, the latent and the twist are averaged over its points, as at inference. The flow uses the twist predicted by the twist head, so the barrier is trained on the same kind of twists it sees at test time. A joint without limits, such as a fan blade, has no zero crossing, so we only constrain its barrier to stay below a negative margin everywhere (illustrated in the Appendix). In this second stage, the last block of the encoder is fine-tuned along with the range head ($h$, $\phi$ and $B$; see the Appendix).

\tightpara{Inference.} For each predicted part, we evaluate the barrier on a grid of values of $u$, from the mean latent and the mean twist of its points. The predicted limits are the two zero crossings of the barrier closest to the input pose $u=0$, one on each side (\cref{fig:barrier}). After rescaling with $\sigma_p$, they give how far the part can move each way from the input pose.

\section{Experiments}
\label{sec:results}

We compare \paper against the \textit{VLM-guided} and \textit{geometry only} methods of \Cref{sec:related} (\cref{tab:comparison}), on the test split of PartNet-Mobility~\cite{xiang2020sapien} and on two held-out benchmarks, Lightwheel~\cite{simready2025,li2026particulate} and ACD~\cite{iliash2026s2o}. We then highlight some properties of the feature space (\cref{ssec:additional-properties}) and conclude with ablations (\cref{ssec:ablations}) on the main design choices.

\subsection{Setup and Comparison with Baselines}
\label{ssec:implemtentation-details}

\begin{table*}[t]
  \centering
  \small
  \setlength{\tabcolsep}{3.5pt}
  \resizebox{\textwidth}{!}{%
  \begin{tabular}{llccccc|ccccc|ccccc}
    \toprule
    & & \multicolumn{5}{c|}{PartNet-Mobility} & \multicolumn{5}{c|}{Lightwheel} & \multicolumn{5}{c}{ACD} \\
    \cmidrule(lr){3-7} \cmidrule(lr){8-12} \cmidrule(lr){13-17}
    & & \multicolumn{3}{c}{Articulated parts} & \multicolumn{2}{c|}{Joints prediction}
    & \multicolumn{3}{c}{Articulated parts} & \multicolumn{2}{c|}{Joints prediction}
    & \multicolumn{3}{c}{Articulated parts} & \multicolumn{2}{c}{Joints prediction} \\
    \cmidrule(lr){3-5} \cmidrule(lr){6-7} \cmidrule(lr){8-10} \cmidrule(lr){11-12} \cmidrule(lr){13-15} \cmidrule(lr){16-17}
    Method & \smash{\shortstack[l]{Test-time\\condition}}
    & gIoU$\uparrow$ & mIoU$\uparrow$ & Art.$\uparrow$ & AE$\downarrow$ & JR@10$\uparrow$
    & gIoU$\uparrow$ & mIoU$\uparrow$ & Art.$\uparrow$ & AE$\downarrow$ & JR@10$\uparrow$
    & gIoU$\uparrow$ & mIoU$\uparrow$ & Art.$\uparrow$ & AE$\downarrow$ & JR@10$\uparrow$ \\
    \midrule
    One part &  & 0.296 & 0.612 & 0.296 & \na & \na & 0.018 & 0.413 & 0.016 & \na & \na & 0.262 & 0.619 & 0.262 & \na & \na \\
    \midrule
    \multicolumn{1}{l}{} & \multicolumn{16}{c}{\textit{VLM-guided}} \\
    \midrule
    Articulate AnyMesh~\cite{qiu2025articulate} & Parts, joints & 0.383 & 0.542 & 0.378 & -- & -- & 0.172 & 0.452 & 0.158 & 21.7 & -- & -- & -- & -- & -- & -- \\
    URDF-Anything~\cite{li2026urdf} & Category, $K$ & 0.319 & 0.392 & 0.312 & 31.6 & 39.2 & 0.071 & 0.235 & 0.060 & 58.1 & 12.9 & 0.172 & 0.289 & 0.163 & 59.8 & 14.0 \\
    URDF-Anything+~\cite{wu2026urdf} & Image & 0.357 & 0.565 & 0.347 & 37.3 & 26.5 & 0.050 & 0.378 & 0.045 & 52.5 & 9.0 & 0.194 & 0.462 & 0.191 & 50.6 & 14.6 \\
    PhysX-Anything~\cite{cao2025physx} & Image & 0.292 & 0.499 & 0.282 & 20.7 & \third{51.2} & $-$0.060 & 0.305 & $-$0.068 & 41.7 & 26.9 & 0.140 & 0.451 & 0.135 & \second{32.2} & 28.6 \\
    GRAM~\cite{lv2026articutable} & Parts, joints & \third{0.408} & \third{0.637} & \third{0.402} & \third{10.0} & 28.3 & \third{0.332} & \third{0.580} & \third{0.313} & \best{13.1} & \third{34.9} & \second{0.434} & \second{0.604} & \second{0.421} & \best{13.8} & \best{44.3} \\
    Instruct-Particulate~\cite{li2026instruct} & Tree, points & -- & -- & -- & -- & -- & \best{0.583} & \best{0.724} & \best{0.542} & \second{13.9} & -- & -- & -- & -- & -- & -- \\
    \midrule
    \multicolumn{1}{l}{} & \multicolumn{16}{c}{\textit{Geometry only}} \\
    \midrule
    PartField~\cite{liu2025partfield} & $K$ & 0.183 & 0.361 & \na & \na & \na & 0.079 & 0.264 & \na & \na & \na & 0.284 & 0.438 & \na & \na & \na \\
    Particulate~\cite{li2026particulate} & none & \second{0.880} & \second{0.884} & \second{0.843} & \best{0.1} & \best{99.4} & \third{0.332} & 0.576 & 0.305 & \third{20.9} & \second{35.2} & \third{0.345} & \third{0.542} & \third{0.337} & \third{35.9} & \third{30.1} \\
    FAMOS~\cite{qu2026famos} & none & 0.299 & 0.477 & 0.292 & 48.0 & 25.3 & 0.031 & 0.285 & 0.027 & 54.2 & 10.7 & 0.133 & 0.372 & 0.131 & 52.8 & 12.4 \\
    \midrule
    \rowcolor{gray!12}
    Ours & $K$ & \best{0.927} & \best{0.936} & \best{0.896} & \second{5.7} & \second{90.4} & \second{0.510} & \second{0.664} & \second{0.482} & 26.0 & \best{57.0} & \best{0.638} & \best{0.733} & \best{0.629} & 53.4 & \second{34.5} \\
    \bottomrule
  \end{tabular}}

  \caption{\textbf{Quantitative results.} We evaluate articulated part segmentation and joint prediction against \textit{VLM-guided} and \textit{geometry only} baselines. \paper is competitive, ranking first or second in 13 of the 15 columns, on in-domain (PartNet-Mobility) and unseen data (Lightwheel and ACD). The Test-time condition column lists what each method is given at test time beyond the shape. Articulate AnyMesh and Instruct-Particulate rely on a commercial VLM API, so their rows are quoted from~\cite{li2026particulate,li2026instruct}.}
  \label{tab:comparison}
\end{table*}

\paragraph{Implementation details.} The encoder is a PVCNN~\cite{liu2019point} and triplane transformer initialized with PartField weights. We find this initialization to speed up training, as this gives the encoder a first notion of object part. The twist head and the motion range module are parametrized by MLPs. \paper is trained with the same training mix as Particulate~\cite{li2026particulate}---PartNet-Mobility and GRScenes~\cite{wang2024grutopia}---along with the Articraft~\cite{zhou2026articraft} dataset. Following Particulate, we keep the assets with at most 16 parts. The encoder and the motion range head are trained for 400 and 30 epochs respectively. Hyperparameters and further details about training and preprocessing are provided in the Appendix.

\tightpara{Articulated parts segmentation.} Following the experimental protocol of Particulate, we evaluate \paper in \Cref{tab:comparison} against state-of-the-art methods on generalized~\cite{rezatofighi2019generalized} and mean Intersection over Union (gIoU and mIoU) at rest pose and gIoU on fully articulated assets (Art.). Our model achieves state-of-the-art performance on the test set of PartNet-Mobility, outperforming VLM-guided models by a wide margin. This suggests that geometry-only approaches perform reliably in-distribution. Beyond that, on the held-out benchmarks, \paper is first on ACD and second on Lightwheel, behind a single \textit{VLM-guided} model, and still surpasses Particulate on both when removing either $K$ or Articraft (see the Appendix).

\tightpara{Joints prediction.} We also report the Angular Error (AE) and the Joint Recall at $10^\circ$ (JR@10). While AE accounts for the precision of the predicted axes, it is averaged over matched joints only and does not penalize missed joints. On every benchmark, at least $96\%$ of predicted axes lie within $1^\circ$ of or perpendicular to the true axis following canonical axis alignment, so mean AE mostly reflects axis swaps. JR@10 counts true joints both found and correctly oriented. \Cref{tab:comparison} shows that \textit{geometry only} models---especially ours and Particulate---perform well in-domain (PartNet-Mobility). On Lightwheel, \paper recovers the most joints (JR@10 $57.0$ vs.\ $35.2$), and on ACD it is second to GRAM, which has the lowest AE on both benchmarks. For motion limits (hinges and slides in the Appendix), \paper recovers $26.2\%$ of Lightwheel hinges vs.\ $24.5\%$ for Particulate and $68.5\%$ vs.\ $24.9\%$ on ACD, while Particulate leads on PartNet-Mobility ($89.2\%$ vs.\ $53.9\%$). \paper is also much faster than \textit{VLM-guided} baselines ($7.1$\,s vs.\ $26$--$664$\,s on Lightwheel; see the Appendix).

\begin{table}[t]
  \centering
  \small
  \setlength{\tabcolsep}{2.5pt}
  \begin{tabularx}{\linewidth}{l>{\hsize=1.25\hsize\centering\arraybackslash}X>{\hsize=0.75\hsize\centering\arraybackslash}X|>{\hsize=1.25\hsize\centering\arraybackslash}X>{\hsize=0.75\hsize\centering\arraybackslash}X}
    \toprule
    & \multicolumn{2}{c|}{Lightwheel \textit{nested}} & \multicolumn{2}{c}{Artiverse \textit{nested}} \\
    \cmidrule(lr){2-3} \cmidrule(lr){4-5}
    Method & Depth $\geq 2$$\uparrow$ & Parent$\uparrow$ & Depth $\geq 2$$\uparrow$ & Parent$\uparrow$ \\
    \midrule
    Particulate~\cite{li2026particulate} & 17.5 & \third{21.2} & \second{42.0} & \best{29.5} \\
    ArtLLM~\cite{wang2026artllm} & \third{27.0} & 13.5 & \third{30.7} & 3.9 \\
    SIMART~\cite{zhang2026simart} & 3.2 & 7.7 & 1.3 & 3.7 \\
    GRAM~\cite{lv2026articutable} & \second{52.4} & \second{37.5} & 27.3 & \third{11.0} \\
    \rowcolor{gray!12}
    \paper & \best{81.0} & \best{40.4} & \best{76.7} & \second{27.7} \\
    \bottomrule
  \end{tabularx}
  \caption{\textbf{Nested kinematic chain recovery.} Evaluation on deep kinematic trees (depth $\geq 2$) on the \textit{nested} subsets of Lightwheel and Artiverse. \paper is given $K$; baselines predict it.}
  \label{tab:deep_chains}
  \vspace{-10pt}
\end{table}

\begin{figure}[!htbp]
\centering
\includegraphics[width=\linewidth]{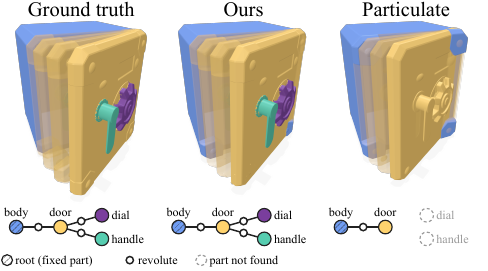}
\caption{\textbf{Kinematic tree prediction.} The chest has a maximum kinematic tree depth of 2. The chest is the root of the tree and the dial and the handle are only attached to the door. While Particulate captures the main door hinge, it does not detect the parts attached to it.}
\label{fig:ktree}
\vspace{-10pt}
\end{figure}

\tightpara{Kinematic tree recovery.} We evaluate the ability of \paper to handle objects with a deep kinematic chain (depth $\geq 2$), on the \textit{nested} subsets of Lightwheel ($63/243$ objects) and Artiverse~\cite{iliash2026artiverse} ($150/673$). Since such configurations are scarce in training mixes, this property is often overlooked and current approaches implicitly assume a kinematic tree depth of 1. However, some methods can derive deep kinematic trees from their parametrization. In \Cref{tab:deep_chains}, we measure the share of objects with a predicted chain ($\text{Depth} \geq 2$) and the share of parts at depth $\geq 2$ attached to the right parent ($\text{Parent}$). \paper outperforms all baselines on Lightwheel and on Artiverse $\text{Depth} \geq 2$, and is second to Particulate on Artiverse $\text{Parent}$ ($27.7\%$ vs.\ $29.5\%$), via an MST over geometry, features, and twists (\cref{ssec:deriving-kinematics}). \Cref{fig:ktree} qualitatively illustrates a depth-2 prediction.

\subsection{Properties of the Learned Features}
\label{ssec:additional-properties}

\begin{figure}[!htbp]
\centering
\includegraphics[width=0.94\linewidth]{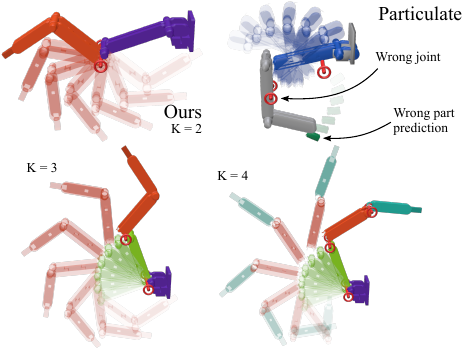}
\caption{\textbf{Kinematic hierarchy.} As the number of clusters $K$ grows from 2 to 4, \paper splits the object along its kinematic chain. In contrast, Particulate predicts two fixed parts (in gray).}
\label{fig:hierarchy_finger}
\vspace{-2pt}
\end{figure}

\tightpara{Kinematic hierarchy.} As shown in \Cref{fig:tree-recovery}, \paper can recover deep kinematic trees from the structure of its feature space. We further find that, by querying an increasing number of target clusters, it refines the parts along the kinematic chain (\cref{fig:hierarchy_finger}). Over all test objects with at least three parts, these partitions are nested ($98$ to $99\%$ of the points stay in their parent cluster, against $91$ to $96\%$ for PartField), and the first split separates the static body from the moving parts ($86$ to $95\%$ of the points, against $63$ to $72\%$ for PartField; see the Appendix).

\begin{figure}[!htbp]
\centering
\includegraphics[width=0.94\linewidth]{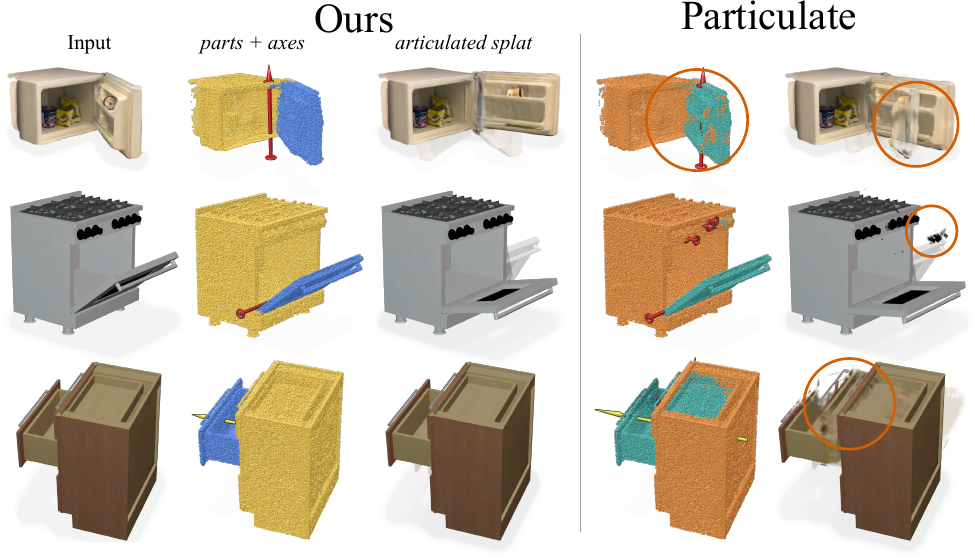}
\caption{\textbf{Results on Gaussian splats.} Predictions on Gaussian splats of a real fridge capture (top row) and of two PARIS~\cite{liu2023paris} objects. \paper recovers accurate parts and axes, while the errors of Particulate break the objects once articulated (circles).}
\label{fig:Gaussian-splats}
\vspace{-6pt}
\end{figure}

\tightpara{Generalization to other modalities and real-world data.} Like PartField, \paper can handle several input modalities by design. However, whether our model generalizes well to these modalities is not obvious. The point distribution of Gaussian splats~\cite{kerbl2023gaussian} is different from a point cloud sampled on a mesh. We qualitatively show in \Cref{fig:Gaussian-splats} that our model predicts plausible kinematics on Gaussian splats, even captured casually (top row). We further highlight in the Appendix that \paper also generalizes well to AI-generated meshes.

\begin{figure}[!htbp]
\centering
\includegraphics[width=0.94\linewidth]{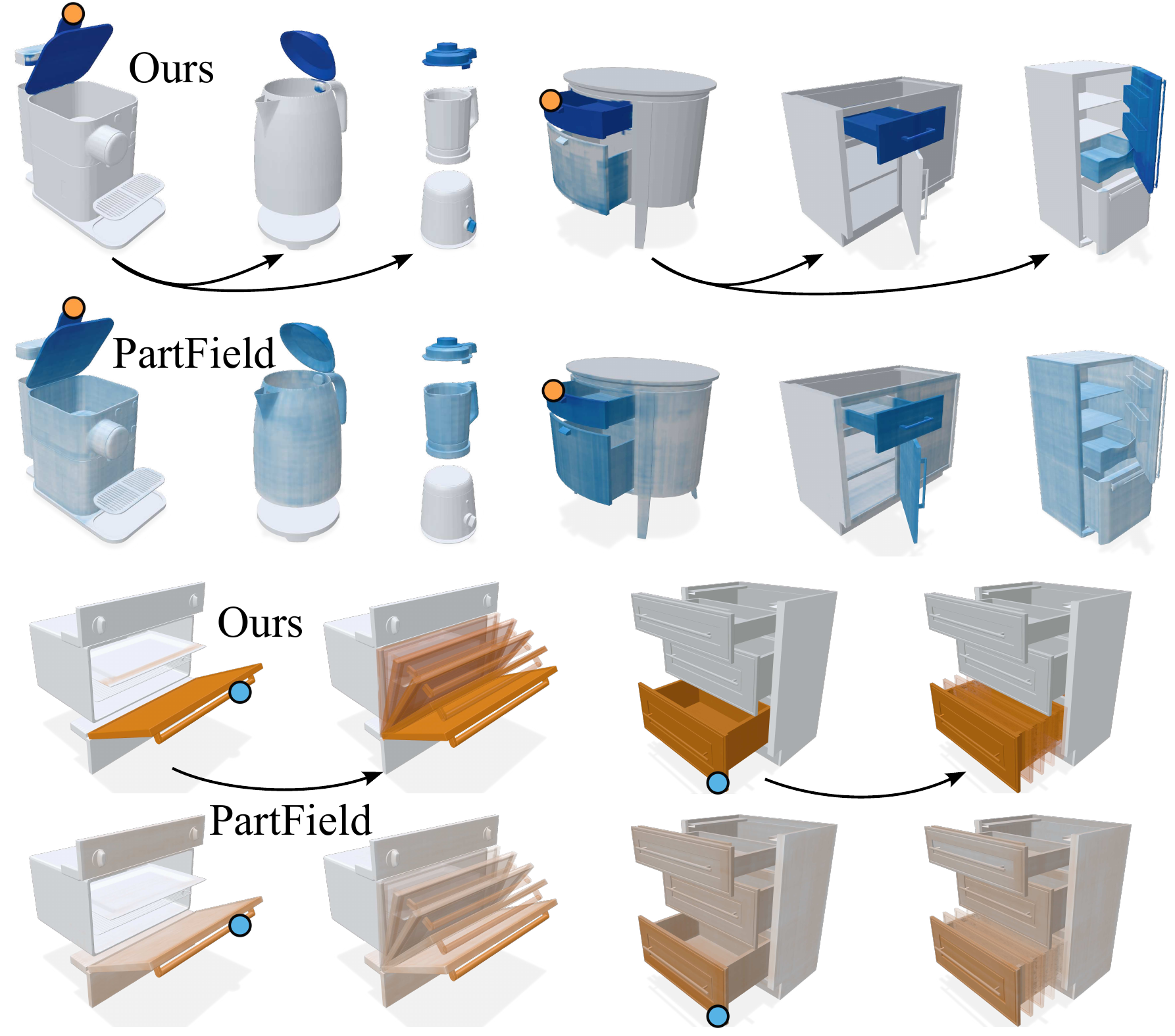}
\caption{\textbf{Part correspondence across categories and poses.} Similarity between the feature of a query point (dot) and every point of objects from other categories (top) or of other poses of the same object (bottom). \paper features match corresponding moving parts, unlike those of PartField.}
\label{fig:cross_correspondence}
\vspace{-10pt}
\end{figure}

\tightpara{Kinematic part correspondence.} We find (\cref{fig:cross_correspondence}, bottom rows) that the features of \paper within a part are consistent over poses. Unlike PartField, however, they are less localized and therefore discriminate less between poses. This visually confirms that the inter-pose contrastive loss term yields the expected behavior, and justifies the introduction of the pose code (\cref{ssec:triplane-encoder}). We also find that \paper features are consistent across objects (\cref{fig:cross_correspondence}, top rows), even though they do not belong to the same semantic category. In the Appendix, we exploit this consistency when several poses of the same object are available, by fusing their predictions. This raises JR@10 on ACD ($34$ to $60$) and PartNet-Mobility ($90$ to $95$), and leaves Lightwheel unchanged.

\subsection{Ablations}
\label{ssec:ablations}

We now validate the design choices of \paper, namely the supervision across poses, the pose code and the latent flow, by removing them one at a time (\cref{tab:ablations}, with additional ablations in the Appendix).

\tightpara{Inter-pose loss.} We first train on a single pose per object, so that the encoder never sees the same part in two different poses. Parts are then recovered less accurately on the three benchmarks (gIoU drops from $0.510$ to $0.439$ on Lightwheel and from $0.640$ to $0.534$ on ACD), and JR@10 falls on Lightwheel and PartNet-Mobility. The share of a part retrieved across categories also drops, by $0.04$ on Lightwheel and $0.08$ on ACD (see the Appendix). Seeing two poses during training therefore helps the features follow articulated parts.

\tightpara{Pose code.} Without the pose code, the features no longer carry the state of the joints (\cref{ssec:triplane-encoder}). Parts are only slightly affected, but hinge limits drop on all three benchmarks (and slide limits on PartNet-Mobility and ACD), as the barrier cannot tell how far a part is from its limits.

\tightpara{Latent flow.} Finally, we replace the flow of \Cref{eq:latent-flow} by a linear path. At rest, this lowers hinge limit recovery on Lightwheel and ACD (tying on PartNet-Mobility) and slightly lowers JR@10 across all three benchmarks, without hurting slide limits. Averaged over five random poses per object, the flow recovers the limits of $4.2 \pm 0.8$ points more hinges (see the Appendix).

\begin{table}[t]
  \centering
  \small
  \setlength{\tabcolsep}{1.6pt}
  \resizebox{\linewidth}{!}{%
  \begin{tabular}{ccc|cccc|cccc|cccc}
    \toprule
    & & & \multicolumn{4}{c|}{PartNet-Mobility} & \multicolumn{4}{c|}{Lightwheel} & \multicolumn{4}{c}{ACD} \\
    \cmidrule(lr){4-7} \cmidrule(lr){8-11} \cmidrule(lr){12-15}
    \shortstack{Inter-\\pose} & \shortstack{Pose\\code} & Flow & gIoU$\uparrow$ & JR@10$\uparrow$ & Hin.$\uparrow$ & Sli.$\uparrow$ & gIoU$\uparrow$ & JR@10$\uparrow$ & Hin.$\uparrow$ & Sli.$\uparrow$ & gIoU$\uparrow$ & JR@10$\uparrow$ & Hin.$\uparrow$ & Sli.$\uparrow$ \\
    \midrule
    \rowcolor{gray!12}
    \checkmark & \checkmark & \checkmark & \underline{0.930} & \textbf{90.4} & \textbf{53.9} & \underline{55.6} & 0.510 & \underline{57.1} & \textbf{26.0} & 9.9 & \textbf{0.640} & 34.5 & \textbf{68.5} & 4.7 \\
               & \checkmark & \checkmark & 0.892 & 79.5 & 52.0 & 44.4 & 0.439 & 53.1 & \underline{25.6} & \underline{13.5} & 0.534 & \textbf{38.9} & \underline{61.9} & \textbf{7.6} \\
    \checkmark &            & \checkmark & 0.919 & 86.1 & 50.0 & 38.1 & \underline{0.511} & \textbf{57.3} & 20.2 & \textbf{13.7} & 0.631 & \underline{37.3} & 60.2 & 1.8 \\
    \checkmark & \checkmark &            & \textbf{0.935} & \underline{88.6} & \textbf{53.9} & \textbf{58.7} & \textbf{0.516} & 55.2 & 24.7 & 10.6 & \underline{0.635} & 34.1 & \underline{61.9} & \underline{6.9} \\
    \bottomrule
  \end{tabular}}
  \caption{\textbf{Ablation of the design choices.} Removing one component at a time from the full \paper model (first row). Hin.\ and Sli.\ are hinge and slide limit recovery (\%).}
  \label{tab:ablations}
  \vspace{-10pt}
\end{table}

\section{Conclusion, limitations and future work}
\label{sec:conclusion}

This work presents \paper, a novel framework that predicts the articulations of 3D objects from a single static pose, by reframing this problem under a contrastive feature learning objective. Given the number of parts, \paper recovers parts more accurately than geometry-only baselines on three benchmarks, competes with VLM-guided models, and captures nested kinematic chains more accurately than both.

We also characterize, through a series of downstream experiments, the structure of the learned space. Notably, \paper encodes the role of each part in the motion, allowing cross-pose and -category correspondence, and exhibits a hierarchical structure following the kinematic properties of an object. Beyond that, \paper handles real-world data captured with other modalities, such as Gaussian splatting, remarkably well and with no further training. This makes it a promising framework for robotic use cases, and helps narrow the sim-to-real gap.

\paper reasons on geometry alone, which also explains its limitations. Geometry does not tell how finely to split an object, so the number of parts is given by the user, who thus controls the granularity of the prediction (\cref{fig:hierarchy_finger}). Likewise, it does not fully determine motion limits, but the barrier at least makes them inspectable. Small parts and objects with many parts also remain challenging. Two natural extensions are semantic conditioning where geometry is ambiguous, and intrinsic descriptors of the surface, which do not change when a part moves rigidly.

\paragraph{Acknowledgments.} Parts of this work were supported by the ERC Consolidator Grant 101087347 (VEGA).

{
    \small
    \bibliographystyle{ieeenat_fullname}
    \bibliography{main}
}

\clearpage
\maketitlesupplementary
\appendix
\raggedbottom
\makeatletter
\setlength{\@fptop}{0pt}\setlength{\@dblfptop}{0pt}
\renewcommand\paragraph{\@startsection{paragraph}{4}{\z@}{6pt}{-1em}{\normalfont\normalsize\bfseries}}
\makeatother
\renewcommand{\tightpara}[1]{\paragraph{#1}}
\setlength{\textfloatsep}{8pt plus 2pt minus 2pt}
\setlength{\floatsep}{7pt plus 2pt minus 2pt}
\setlength{\dbltextfloatsep}{10pt plus 2pt minus 2pt}
\setlength{\intextsep}{8pt plus 2pt minus 2pt}

We first provide details about the parametrization of \paper, along with the experimental setup (\cref{sec:method_details}). We then present additional experiments (\cref{sec:additional_experiments}). Finally, we report further ablations on design choices and training data (\cref{sec:ablations}).

\section{Method details}
\label{sec:method_details}

We recall that the predicted quantities carry a hat: $\boldsymbol{\hat{\,\cdot\,}}$.

\subsection{Twist reduction}
\label{sec:twist_reduction}

\begin{figure}[!htbp]
\centering
\includegraphics[width=\linewidth]{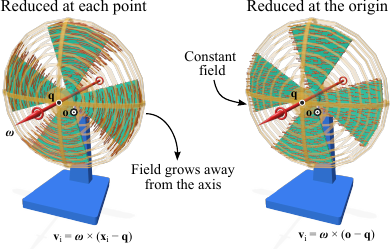}
\caption{\textbf{Twist reduction.} \textit{Left}: Each twist vector is expressed relative to the position of the corresponding point. A point farther away from the rotation axis moves faster than closer points. Hence, the twist field grows linearly as we move away from the axis. \textit{Right}: The twist is reduced at a point that does not depend on the part itself, resulting in a constant field on the part.}
\label{fig:twist-reduction}
\vspace{-4pt}
\end{figure}

As introduced in \Cref{ssec:problem-definition}, the twist field of a rigid part can be reduced at any point. A natural choice for deriving this field is to reduce it at the point where it acts (\cref{fig:twist-reduction}, \textit{left}). However, we find that fitting such a field is challenging for \paper. Thus, we adopt another reduction method. For each part, its twist field is reduced at the origin $\mathbf{o}$ of the normalized object frame, the center of its bounding box. All the points of a rigid part then share the same twist (\cref{fig:twist-reduction}, \textit{right}), and the points of a fixed part have a zero twist. We note that both formulations are equivalent and linked by the \textit{rigid body velocity equation}:
\begin{equation}
\mathbf{v}(\mathbf{x}) = \mathbf{v}(\mathbf{o}) + \boldsymbol{\omega} \times (\mathbf{x} - \mathbf{o}),
\label{eq:varignon}
\end{equation}
where $\mathbf{v}(\mathbf{x})$ and $\mathbf{v}(\mathbf{o})$ are respectively the linear components of the point- and origin-reduced twists. Target twists use unit direction ($\lVert \boldsymbol{\omega} \rVert = 1$ for revolute joints and $\lVert \mathbf{v} \rVert = 1$ for prismatic joints) oriented along positive joint travel. Note that for a prismatic joint, $\boldsymbol{\omega} = \mathbf{0}$, so the two reductions coincide and the twist is already constant over the part.

\subsection{Pose code}
\label{sec:pose_code}

The target of the pose code is a Fourier encoding of the travel $t_i$ of the joint (\cref{ssec:triplane-encoder}):
\begin{equation}
E(t) = \frac{1}{\sqrt{M}} \Big[ \cos(k \pi t),\; \sin(k \pi t) \Big]_{k=1}^{M},
\label{eq:pose-code}
\end{equation}
with $M = 16$ frequencies. On fixed parts, we set $E = \mathbf{0}$. The lowest frequency has a period of $t = 2$. This is one full turn for a revolute joint, and a translation of $2/1.8\simeq 1.1$ times the largest side of the object for a prismatic joint (we elaborate on the $1.1$ factor in \cref{sec:training_details}). Thus, two states of a joint never share a code. For a joint without limits, $t_i$ is measured from the rest pose. The pose code is supervised with the following terms:
\begin{equation}
\mathcal{L}_{\text{abs}} = \frac{1}{N} \sum_{i=1}^{N} \big\lVert \hat{\mathbf{c}}_i - E(t_i) \big\rVert^2 ,
\label{eq:pose-abs}
\end{equation}
applied in both poses of a training pair, and, for the two input poses (\cref{fig:pipeline}),
\begin{equation}
\mathcal{L}_{\text{rel}} = \frac{1}{N} \sum_{i=1}^{N} \big\lVert \hat{\mathbf{c}}_i^A - R_{\Delta_i}\, \hat{\mathbf{c}}_i^B \big\rVert^2 ,
\label{eq:pose-rel}
\end{equation}
where $\Delta_i = (\theta_i^A - \theta_i^B)/\sigma_p$ is the motion of the joint of point $i$ between the two poses, and $R_{\Delta_i}$ is a block-diagonal matrix that rotates the $k$-th $(\cos, \sin)$ pair of $\hat{\mathbf{c}}_i^B$ by $k \pi \Delta_i$.

Thanks to $\mathcal{L}_{\text{abs}}$, we overcome the invariance enforced by the contrastive loss so features carry information about where a part sits in its range. Because $\mathcal{L}_{\text{abs}}$ alone does not directly constrain consistency across poses, we add $\mathcal{L}_{\text{rel}}$ to enforce equivariance of the pose code to the relative joint motion between the two poses.

\subsection{Kinematic tree construction}
\label{sec:tree_cost}

Following \Cref{ssec:deriving-kinematics}, we recover the kinematic tree $\mathcal{T}$ as the minimum spanning tree over the parts. We start by constructing a complete graph over the predicted parts and associate each edge with the following weight:

\begin{equation}
\medmuskip=2mu \thickmuskip=3mu
w_{pq} = \underbrace{\lVert \bar{\mathbf{x}}_p - \bar{\mathbf{x}}_q \rVert\vphantom{\big(}}_{\wgeo} + \underbrace{\lVert \skew{2}{\bar}{\skew{2}{\hat}{\mathbf{f}}}_p - \skew{2}{\bar}{\skew{2}{\hat}{\mathbf{f}}}_q \rVert\vphantom{\big(}}_{\wfeat} + \underbrace{\tfrac{1}{4} \big( 1 - \lvert \cos(\skew{3}{\bar}{\skew{3}{\hat}{\boldsymbol{\xi}}}_p, \skew{3}{\bar}{\skew{3}{\hat}{\boldsymbol{\xi}}}_q) \rvert \big)}_{\wtwist}.
\label{eq:mst-cost}
\end{equation}
\begin{itemize}
\item \wgeo{} is the distance between the centroids $\bar{\mathbf{x}}_p$ and $\bar{\mathbf{x}}_q$ of the two parts. It favors edges between parts that are close in space, as a child part is physically attached to its parent. But this alone is not enough, since two articulated parts can be spatially close while far apart in kinematic tree distance.
\item \wfeat{} is the Euclidean distance between the $\ell_2$-normalized mean features $\skew{2}{\bar}{\skew{2}{\hat}{\mathbf{f}}}_p$ and $\skew{2}{\bar}{\skew{2}{\hat}{\mathbf{f}}}_q$ of the two parts. Since the tree margin (\cref{eq:tree-margin}) pushes features apart with the kinematic tree distance, parts that are adjacent in the tree are also the closest in feature space.
\item \wtwist{} compares the directions of the mean twists $\skew{3}{\bar}{\skew{3}{\hat}{\boldsymbol{\xi}}}_p$ and $\skew{3}{\bar}{\skew{3}{\hat}{\boldsymbol{\xi}}}_q$, and favors edges between parts with aligned motions. The mean twist is a meaningful descriptor of a part since the origin-reduced twist is constant over each rigid part (\cref{ssec:problem-definition}).
\end{itemize}

The root of $\mathcal{T}$ is the static part from the joint readout (\cref{sec:joint_readout}), and every edge is then directed away from it.

\subsection{Motion range}
\label{sec:range_details}

\begin{figure}[!htbp]
\centering
\includegraphics[width=\linewidth]{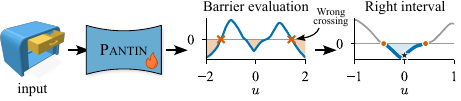}
\caption{\textbf{Valid interval determination.} After evaluating the barrier on $[-2, 2]$, spurious negative intervals can appear outside the valid range (orange, marked with $\times$). We choose the interval containing $u = 0$ (blue).}
\label{fig:barrier_pipeline}
\end{figure}

\begin{figure}[!htbp]
\centering
\includegraphics[width=\linewidth]{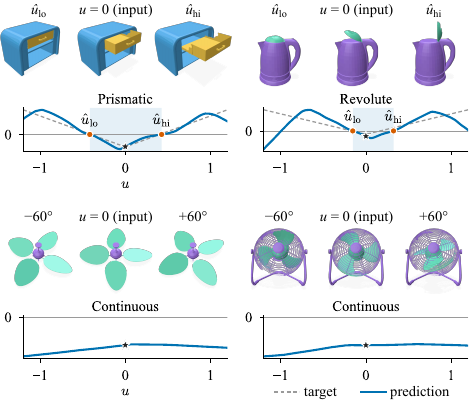}
\caption{\textbf{Barrier profiles.} \textit{Top}: A prismatic joint and a revolute joint. Their barriers cross zero at the predicted limits (dots), one on each side of the input pose (star). \textit{Bottom}: Cases of continuous joints. Their barriers stay negative over the grid, so that no limit is found.}
\label{fig:barrier_cases}
\vspace{-4pt}
\end{figure}

Complementing \Cref{ssec:predicting-range-motion}, \Cref{alg:limits} reads the limits of a predicted part from its barrier, evaluated on a regular grid $\mathcal{U}$ in $[-2, 2]$. The training objective, however, weakly constrains the shape of the barrier outside of the valid interval, and we observe that it tends to decrease and yields spurious zero crossings (\cref{fig:barrier_pipeline}, \textit{center}). We therefore identify the valid interval as the one containing $u=0$, searching within $|u| \le 0.1$ to tolerate small barrier noise when $u = 0$ sits on a limit. When the barrier has no zero crossing in $[-2, 2]$, the joint is considered continuous (\cref{fig:barrier_cases}, \textit{bottom}).

\begin{algorithm}[H]
\caption[\textsc{Limits}]{\textsc{Limits finding}: travels from the input pose to the two limits of a predicted part $p$.\newline\textbf{Input:} $\skew{2}{\hat}{\mathbf{f}}_i, \hat{\mathbf{c}}_i, \skew{3}{\hat}{\boldsymbol{\xi}}_i$ for $i \in p$\newline\textbf{Output:} $\sigma_p \hat{u}_{\text{lo}}, \sigma_p \hat{u}_{\text{hi}}$}
\label{alg:limits}
\small
\begin{algorithmic}
\State $\bar{z} \gets \operatorname{mean}_i h(\skew{2}{\hat}{\mathbf{f}}_i, \hat{\mathbf{c}}_i)$, \ $\bar{\boldsymbol{\xi}} \gets \operatorname{mean}_i \skew{3}{\hat}{\boldsymbol{\xi}}_i$
\State $\hat{g}(u) \gets B\big(\bar{z}(u)\big)$ for $u \in \mathcal{U}$ \Comment{flow of \cref{eq:latent-flow} from $(\bar{z}, \bar{\boldsymbol{\xi}})$}
\If{$\hat{g}(u) \geq 0$ for all $u \in \mathcal{U}$}
  \State \Return $0, 0$ \Comment{no valid interval}
\EndIf
\State $u^\star \gets \arg\min_{|u| \leq 0.1} \hat{g}(u)$
\If{$\hat{g}(u^\star) \geq 0$}
  \State $u^\star \gets \arg\min_{u \,:\, \hat{g}(u) < 0} |u|$
\EndIf
\State $\hat{u}_{\text{lo}}, \hat{u}_{\text{hi}} \gets$ zero crossings of $\hat{g}$ around $u^\star$ \Comment{continuous if none}
\State \Return $\sigma_p \hat{u}_{\text{lo}}, \sigma_p \hat{u}_{\text{hi}}$
\end{algorithmic}
\end{algorithm}

\subsection{Label refinement}
\label{sec:label_refinement}

As described in \Cref{ssec:deriving-kinematics}, we use spherical $k$-means on the features output by \paper as an initial guess to label the points. However, the feature space does not perfectly match the detailed structure of the object. We hypothesize that it stems from the absence of direct supervision in the 3D space, leading to a loss of fine-grained spatial information. At inference, we therefore reintroduce spatial information with the following post-processing steps.

\tightpara{Mesh vote.} Each mesh face takes the majority label of the points sampled on it, and each edge-connected component of the mesh then takes the label covering most of its area, as in PartField~\cite{liu2025partfield} and Particulate~\cite{li2026particulate}. A label is thus constant on a mesh component.

\tightpara{Static absorption.} We observe that the static part of objects (\cref{sec:joint_readout}) is often composed of frames, rails, and hinges to which the articulated parts are attached. Yet, the features corresponding to those components are often falsely attached to the moving parts with $k$-means. We therefore attach every mesh component whose mean feature is farther than a cosine distance $\delta$ from the centroid of every moving part to the static part. Centroids are then recomputed until the labels are stable. In practice, we set $\delta = 0.05$.

\tightpara{Spatial coherence.} After the mesh vote, a part can still keep small islands far from its main body, where a mesh component spans several parts or a few points were wrongly voted. On the 12-nearest-neighbor graph of the points, every connected component holding less than $10\%$ of its part is dissolved into the neighboring parts by a majority vote.

\tightpara{Connected components.} A moving part is one rigid body, so it forms a single connected component. Each part other than the static one keeps its largest component on the same graph, and its other components join the static part.

\begin{figure}[!htbp]
\centering
\includegraphics[width=\linewidth]{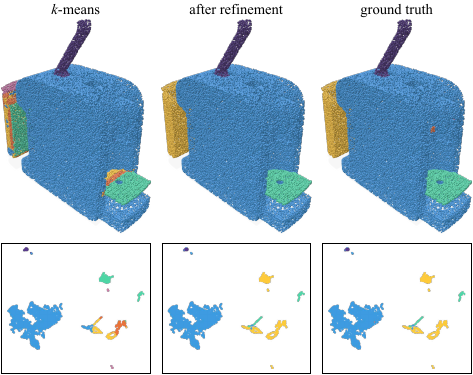}
\caption{\textbf{Label refinement.} Initial $k$-means clustering (\textit{left column}), refined labels (\textit{middle column}), and ground truth (\textit{right column}), together with the corresponding 2D feature-space projection (\textit{bottom}).}
\label{fig:label_refinement}
\end{figure}

\Cref{fig:label_refinement} illustrates the effect of these steps qualitatively, and \Cref{tab:refinement_steps} reports the segmentation gIoU after each stage. On Lightwheel and ACD, the mesh vote brings the largest jump ($+0.164$ and $+0.112$ gIoU), and each subsequent step further increases gIoU. On PartNet-Mobility, static absorption accounts for the main improvement ($+0.104$ gIoU), as it recovers small frame components of the static body initially assigned to moving parts.

\definecolor{gainup}{HTML}{3A7D34}
\definecolor{gaindown}{HTML}{8E2B2B}
\begin{table}[H]
  \centering
  \footnotesize
  \setlength{\tabcolsep}{3pt}
  \begin{tabular}{@{}llll@{}}
    \toprule
    Step (gIoU$\uparrow$) & PartNet-Mobility & Lightwheel & ACD \\
    \midrule
    $k$-means & 0.839 & 0.316 & 0.468 \\
    \,+mesh vote & \mbox{0.815 {\scriptsize\textcolor{gaindown}{$\downarrow$\,0.024}}} & \mbox{0.480 {\scriptsize\textcolor{gainup}{$\uparrow$\,0.164}}} & \mbox{0.580 {\scriptsize\textcolor{gainup}{$\uparrow$\,0.112}}} \\
    \,+static absorption & \mbox{0.919 {\scriptsize\textcolor{gainup}{$\uparrow$\,0.104}}} & \mbox{0.485 {\scriptsize\textcolor{gainup}{$\uparrow$\,0.005}}} & \mbox{0.590 {\scriptsize\textcolor{gainup}{$\uparrow$\,0.010}}} \\
    \,+spatial coherence & \mbox{0.926 {\scriptsize\textcolor{gainup}{$\uparrow$\,0.007}}} & \mbox{0.497 {\scriptsize\textcolor{gainup}{$\uparrow$\,0.012}}} & \mbox{0.633 {\scriptsize\textcolor{gainup}{$\uparrow$\,0.043}}} \\
    \rowcolor{gray!12}
    \,+connected components & \mbox{0.927 {\scriptsize\textcolor{gainup}{$\uparrow$\,0.001}}} & \mbox{0.510 {\scriptsize\textcolor{gainup}{$\uparrow$\,0.013}}} & \mbox{0.638 {\scriptsize\textcolor{gainup}{$\uparrow$\,0.005}}} \\
    \midrule
    Particulate~\cite{li2026particulate} & 0.880 & 0.332 & 0.345 \\
    \bottomrule
  \end{tabular}
  \caption{\textbf{Label refinement.} We report the gain in gIoU at rest pose after applying each post-processing step. For comparison, we report the results of Particulate from \Cref{tab:comparison} in the last row.}
  \label{tab:refinement_steps}
\end{table}

\subsection{Joint readout}
\label{sec:joint_readout}

As outlined in \Cref{ssec:deriving-kinematics}, the joint of each moving part is fit on the predicted twists of its points. From the part's mean predicted twist $(\bar{\hat{\mathbf{v}}}, \bar{\hat{\boldsymbol{\omega}}})$, the joint is classified as revolute when $\lVert \bar{\hat{\boldsymbol{\omega}}} \rVert \geq \tfrac{1}{3} \lVert \bar{\hat{\mathbf{v}}} \rVert$, taking direction $\bar{\hat{\boldsymbol{\omega}}} / \lVert \bar{\hat{\boldsymbol{\omega}}} \rVert$ and origin from the per-point median least-squares vote, and prismatic otherwise along $\bar{\hat{\mathbf{v}}} / \lVert \bar{\hat{\mathbf{v}}} \rVert$. We complete the readout with the following rules.

\tightpara{Static part.} We assume that every object is composed of only one static body and $K - 1$ moving parts. The cluster with the smallest median twist norm is designated as static, and every remaining part is assigned a joint regardless of its twist magnitude.

\tightpara{Mount axis.} We call \emph{weak parts} the moving parts whose twist norm falls below $15\%$ of the strongest twist on the object, as their motion is poorly captured by the twist field (typically small knobs or buttons). Their axis is instead aligned with the dominant normal of the surrounding surface (knobs rotate about their mounting normal, whereas buttons and drawers translate along it).

\tightpara{Weak parts and slide travel.} Because the twist field provides little motion signal on weak parts, their predicted limits are unreliable. We therefore keep their predicted joint type and axis, but set their displacement to zero when articulating the object. Separately, the predicted travel of any prismatic joint is capped at the extent of its part along the joint axis.

\Cref{tab:joint_readout} evaluates these rules incrementally. Assigning a joint to every non-static part yields the largest JR@10 gain on every benchmark, by recovering joints that the raw twist fit classifies as fixed. The mount axis adds $+5.5$ points of JR@10 on Lightwheel and $+1.7$ on ACD, while capping slide travel raises slide limit recovery from $5.3\%$ to $10.1\%$ on Lightwheel and from $49.2\%$ to $55.6\%$ on PartNet-Mobility.

\begin{table}[t]
  \centering
  \small
  \setlength{\tabcolsep}{2.2pt}
  \resizebox{\linewidth}{!}{%
  \begin{tabular}{l|cc|cc|cc}
    \toprule
    & \multicolumn{2}{c|}{PartNet-Mobility} & \multicolumn{2}{c|}{Lightwheel} & \multicolumn{2}{c}{ACD} \\
    \cmidrule(lr){2-3} \cmidrule(lr){4-5} \cmidrule(lr){6-7}
    Joint readout & JR@10$\uparrow$ & AE$\downarrow$ & JR@10$\uparrow$ & AE$\downarrow$ & JR@10$\uparrow$ & AE$\downarrow$ \\
    \midrule
    Twist fit only & 80.1 & 8.3 & 35.3 & 27.0 & 24.0 & 53.2 \\
    + static part & 91.0 & 5.8 & 51.2 & 31.2 & 32.8 & 54.3 \\
    \rowcolor{gray!12}
    + mount axis & 90.4 & 5.7 & 56.7 & 26.3 & 34.5 & 53.3 \\
    \bottomrule
  \end{tabular}}
  \caption{\textbf{Effect of the joint readout rules.} Rules are added incrementally on \paper at rest pose.}
  \label{tab:joint_readout}
\end{table}

\subsection{Training and implementation details}
\label{sec:training_details}

Complementing \Cref{ssec:implemtentation-details}, \Cref{tab:hyperparameters} summarizes the hyperparameters of both training stages and the datasets. Each input pose is centered on its bounding box and scaled to a longest side of $1.8$, like in PartField~\cite{liu2025partfield}. For a prismatic joint, a reduced-coordinate period of $2$ therefore corresponds to a translation of $2/1.8 \simeq 1.1$ times the largest side of the object (\cref{sec:pose_code}).

\tightpara{Range stage.} The motion range module is trained in a second stage starting from the trained encoder. The last transformer block of the encoder is fine-tuned at the same time. Its objective combines the range loss with the single-pose terms of \Cref{eq:encoder-loss}:
\begin{equation}
\mathcal{L}_{\text{stage 2}} = \mathcal{L}_{\text{range}} + \mathcal{L}_{\text{inter-part}} + \lambda_{\text{twist}} \, \mathcal{L}_{\text{twist}} + \lambda_{\text{abs}} \, \mathcal{L}_{\text{abs}}.
\label{eq:stage-loss}
\end{equation}
During this stage, $25\%$ of the training inputs are sampled at the rest pose, matching the standard test-time setting. We unfreeze only the last encoder block so that the range head can adapt without disturbing rest-pose features.

\tightpara{Architecture and optimization.} The projection $h$ is a two-layer MLP with LayerNorm on its $448$ input channels, the flow field $\phi$ is a three-layer MLP of width $128$ with SiLU activations taking $[\hat{z}, \skew{3}{\hat}{\boldsymbol{\xi}}]$, and the barrier $B$ is a two-layer MLP with $64$ hidden units. To prevent numerical blow-up during integration, we bound each velocity component via $b \tanh(\phi / b)$ with $b = 10$. The flow (\cref{eq:latent-flow}) is integrated from $0$ to $u$ with an $8$-step RK4 solver of step size $u/8$, allowing different values of $u$ to be batched together. In training, each point and each part samples two inner offsets uniformly within $[u_{\text{lo}}, u_{\text{hi}}]$ and two outer offsets uniformly within $0.5$ beyond the limits. The per-point term of $\mathcal{L}_{\text{range}}$ is computed on $8{,}192$ random points per step, while the per-part term averages over all $N$ points. Most visuals in the paper are rendered with Polyscope~\cite{polyscope}.

\begin{table}[t]
  \centering
  \footnotesize
  \setlength{\tabcolsep}{4pt}
  \renewcommand{\arraystretch}{0.97}
  \begin{tabularx}{\columnwidth}{@{}l>{\raggedright\arraybackslash}X@{}}
    \toprule
    Hyperparameter & Value (encoder / range stage) \\
    \midrule
    \multicolumn{2}{@{}l}{\emph{Losses}} \\
    Inter-part weight & 1 \\
    Inter-pose weight & 1 / not used \\
    Twist weight & 4 (smooth-$\ell_1$, $\beta = 0.1$) \\
    Pose code weights (absolute, relative) & 1, 1 / 1, not used \\
    Range weights (limits, values, per part) & not used / 1, 1, 1 \\
    Tree margin $\alpha$ & 0.2 \\
    Temperature $\tau$ & 1 \\
    Pose code frequencies $M$ & 16 \\
    \midrule
    \multicolumn{2}{@{}l}{\emph{Model}} \\
    Encoder & PartField triplane transformer, from its Objaverse checkpoint \\
    Triplane channels & 448 (416 feature + 32 pose code) \\
    Transformer width & 1024 \\
    Normals branch & 8 Fourier bands, 64 dimensions \\
    Twist head width & 64 \\
    Latent $z$ dimension & 128 \\
    Flow network $\phi$ width & 128 \\
    Flow solver & RK4, 8 steps, velocity bound 10 \\
    Barrier grid at inference & $u \in [-2, 2]$, step 0.02 \\
    \midrule
    \multicolumn{2}{@{}l}{\emph{Training}} \\
    Points per object $N$ & 100{,}000 \\
    Anchors per object & 1{,}024 \\
    Positives per anchor & 1 \\
    Negatives per anchor $K_{\text{neg}}$ & 256 (128 uniform, 128 feature-hard) \\
    Inter-pose negatives per anchor & 256 uniform / not used \\
    Barrier points per object & not used / 8{,}192 \\
    Values of $u$ per barrier point & not used / 7 (2 limits, input, 2 inside, 2 outside) \\
    Poses per object & 2 / 1 \\
    Joint states & Beta(0.5, 0.5) over each range. Rest pose with probability 0.25 \\
    Augmentation & quarter turns about $z$, scale $\mathcal{N}(1, 0.025)$, translation $\mathcal{N}(0, 0.036)$ \\
    Optimizer & AdamW, weight decay 0.01 \\
    Learning rate & $10^{-4}$ / $10^{-4}$ heads, $2\times10^{-5}$ last encoder block, rest frozen \\
    Warm-up & 500 steps \\
    Schedule & constant, then cosine annealing, last 50 / 10 epochs \\
    Epochs & 400 / 30 \\
    Batch size & 8 / 4 objects \\
    Gradient clipping & 5 \\
    \midrule
    \multicolumn{2}{@{}l}{\emph{Datasets}} \\
    PartNet-Mobility, train & 2{,}114 \\
    GRScenes, train & 3{,}528 \\
    Articraft, train & 9{,}678 / not used \\
    Total, train & 15{,}320 / 5{,}642 \\
    PartNet-Mobility, test & 77 \\
    Lightwheel, test & 243 (63 nested) \\
    ACD, test & 135 \\
    Artiverse, test & 673 (150 nested) \\
    \bottomrule
  \end{tabularx}
  \caption{\textbf{Hyperparameters.}}
  \label{tab:hyperparameters}
\end{table}

\subsection{Data and evaluation protocol}
\label{sec:data}

\paragraph{Training datasets and poses.} \paper is trained on PartNet-Mobility~\cite{xiang2020sapien} excluding the SINGAPO test split~\cite{liu2025singapo}, GRScenes~\cite{wang2024grutopia} converted from USD, and Articraft~\cite{zhou2026articraft}, keeping objects with at most $16$ parts after merging links joined by fixed joints. Because Articraft's limits are LLM-annotated and contain non-physical outliers, we exclude assets with hinge limits beyond $2\pi$ or slide limits beyond $5$\,m when training the encoder, and train the range module exclusively on PartNet-Mobility and GRScenes (\cref{tab:hyperparameters}). During training, bounded joints are sampled independently via $\mathrm{Beta}(0.5, 0.5)$ over their range to favor states near the limits, and continuous joints uniformly in $(-\pi, \pi)$. For the encoder, the second pose of a pair is the rest pose with probability $0.25$ and an independent draw otherwise. Its points are transformed rigidly from the first pose to preserve point-to-point correspondence, and both poses undergo independent normalization and augmentation (\cref{tab:hyperparameters}).

\tightpara{Benchmarks and nested subsets.} We evaluate at rest pose on PartNet-Mobility and two held-out benchmarks, Lightwheel~\cite{simready2025,li2026particulate} and ACD~\cite{iliash2026s2o}, and additionally use the test split of Artiverse~\cite{iliash2026artiverse} for deep kinematic chains (\cref{tab:deep_chains}). Every asset is loaded in a $z$-up frame, normalized as in training, and sampled with $100{,}000$ uniform surface points and face normals using a fixed seed per object. An object belongs to a nested subset if it contains at least one movable part at depth $\geq 2$ from the root and can be scored across all baselines. This yields the nested Lightwheel and Artiverse subsets (\cref{tab:hyperparameters}), while the PartNet-Mobility and ACD test splits contain no nested chains.

\tightpara{Metrics.} Following Particulate~\cite{li2026particulate}, predicted and ground-truth parts are matched one-to-one via Hungarian assignment on rest-pose centroid distances. Matched pairs are scored by axis-aligned bounding-box generalized IoU, with $-1$ for unmatched parts, and standard IoU, with $0$ for unmatched parts, averaged symmetrically over predicted and ground-truth parts. For Art., each part's bounding box is articulated from rest to its upper limit by its own predicted joint and limit, and matched moved boxes are compared by gIoU. AE is the unsigned angle between matched movable axes, averaged per object and then across objects. JR@10 is the fraction of all true movable joints matched to a moving prediction within $10^\circ$. On nested subsets, $\text{Depth} \geq 2$ is the fraction of objects with a predicted chain of depth at least $2$, and $\text{Parent}$ is the fraction of deep ground-truth parts whose dominant predicted part has the correct ground-truth parent in the predicted tree.

\tightpara{Baselines.} Articulate AnyMesh~\cite{qiu2025articulate} and Instruct-Particulate~\cite{li2026instruct} rely on commercial VLM APIs and are quoted from~\cite{li2026particulate,li2026instruct}. All other baselines are evaluated at rest pose using their official code and checkpoints, transferring their labels to the evaluation points by nearest neighbor, or through mesh faces for Particulate. Image-conditioned baselines receive standard $1024 \times 1024$ renders from a fixed viewpoint. Because Articulate AnyMesh and FAMOS do not predict motion limits, their Art.\ scores use ground-truth ranges. We also apply the following protocol adaptations: for URDF-Anything~\cite{li2026urdf}, we raise the maximum output length from $512$ to $1536$ tokens to avoid truncating multi-part objects. For PhysX-Anything~\cite{cao2025physx}, which generates its own geometry, we align its output to the ground-truth bounding box via a label-free similarity transform and upright quarter-turn. For GRAM~\cite{lv2026articutable}, we use its high-recall joint selection, matching or exceeding its reported Lightwheel scores. For Particulate~\cite{li2026particulate} on ACD, we deduplicate mesh faces so that its mesh refinement activates, raising gIoU from $0.184$ to $0.345$. For FAMOS~\cite{qu2026famos}, which is trained on open states, we pass the uniform surface points, its strongest rest-pose input, though it drops from $0.700$ gIoU at random poses to $0.299$ at rest on PartNet-Mobility. We note that the training splits of URDF-Anything, URDF-Anything+~\cite{wu2026urdf}, and PhysX-Anything overlap with our PartNet-Mobility test set. In \Cref{tab:deep_chains}, ArtLLM~\cite{wang2026artllm} and SIMART~\cite{zhang2026simart} are evaluated in their native $y$-up unit box, and failed predictions are counted as flat trees.

\section{Additional experiments}
\label{sec:additional_experiments}

\subsection{Joint limits}
\label{sec:joint_limits}

Following the evaluation in \Cref{ssec:implemtentation-details}, we compare the motion limits predicted by \paper against the baselines with released checkpoints that output limits, namely Particulate~\cite{li2026particulate}, URDF-Anything~\cite{li2026urdf}, and PhysX-Anything~\cite{cao2025physx}. True movable parts with bounded ranges are matched to predictions by Hungarian centroid assignment as in \Cref{tab:comparison}. A prediction succeeds if the matched part has the right joint type, predicts both limits, and estimates the total travel, upper minus lower limit, within $15^\circ$ for hinges or $5\%$ of the object's largest side for slides.

\Cref{tab:joint_limits} reports the results. On in-domain PartNet-Mobility, Particulate leads by a wide margin, with a $1.5^\circ$ median error against $11.4^\circ$ for \paper. On the held-out benchmarks, however, the ranking shifts and \paper outperforms Particulate on Lightwheel and leads on ACD hinges ($68.5\%$ vs.\ $24.9\%$). It also surpasses both \textit{VLM-guided} baselines in limit recovery rate on every benchmark and joint family. Prismatic limits remain the hardest regime out of distribution.

\begin{table*}[t]
  \centering
  \small
  \setlength{\tabcolsep}{3.5pt}
  \begin{tabular}{ll|ccc|ccc|ccc|ccc}
    \toprule
    & & \multicolumn{3}{c|}{URDF-Anything~\cite{li2026urdf}} & \multicolumn{3}{c|}{PhysX-Anything~\cite{cao2025physx}} & \multicolumn{3}{c|}{Particulate~\cite{li2026particulate}} & \multicolumn{3}{c}{\paper} \\
    \cmidrule(lr){3-5} \cmidrule(lr){6-8} \cmidrule(lr){9-11} \cmidrule(lr){12-14}
    Benchmark & Joints & Type$\uparrow$ & Err.$\downarrow$ & Succ.$\uparrow$ & Type$\uparrow$ & Err.$\downarrow$ & Succ.$\uparrow$ & Type$\uparrow$ & Err.$\downarrow$ & Succ.$\uparrow$ & Type$\uparrow$ & Err.$\downarrow$ & Succ.$\uparrow$ \\
    \midrule
    PartNet-Mobility & hinges & 57.8 & \underline{6.2} & 35.3 & 67.6 & 60.0 & 27.5 & \textbf{100.0} & \textbf{1.5} & \textbf{89.2} & \underline{94.1} & 11.4 & \underline{53.9} \\
                      & slides & 25.4 & 5.8 & 7.9 & 42.9 & 20.5 & 11.1 & \textbf{100.0} & \textbf{0.5} & \textbf{100.0} & \underline{88.9} & \underline{3.5} & \underline{55.6} \\
    \midrule
    Lightwheel & hinges & 23.7 & 85.9 & 6.7 & 42.4 & 90.0 & 2.1 & \underline{53.2} & \underline{24.7} & \underline{24.5} & \textbf{79.4} & \textbf{12.3} & \textbf{26.2} \\
                & slides & 18.5 & 15.6 & 3.7 & 22.3 & 17.5 & 5.9 & \underline{28.9} & \textbf{8.6} & \underline{8.8} & \textbf{34.9} & \underline{9.0} & \textbf{10.1} \\
    \midrule
    ACD & hinges & 40.3 & \underline{7.4} & \underline{26.0} & 47.0 & 90.0 & 7.2 & \underline{55.2} & 27.4 & 24.9 & \textbf{90.1} & \textbf{3.4} & \textbf{68.5} \\
         & slides & 13.0 & 13.3 & 1.8 & \textbf{22.7} & 48.3 & 2.2 & \textbf{22.7} & \textbf{7.4} & \textbf{5.8} & 20.9 & \underline{8.8} & \underline{4.7} \\
    \bottomrule
  \end{tabular}
  \caption{\textbf{Joint limits.} Evaluation at rest pose on bounded ground-truth joints. Type: share with the right predicted joint type (\%). Err.: median travel error on those, in degrees for hinges and \% of the object's largest side for slides. Succ.: limit recovery rate (\cref{sec:joint_limits}, \%).}
  \label{tab:joint_limits}
\end{table*}

\subsection{Evaluation on arbitrary input poses}
\label{sec:random_poses}

\begin{figure*}[t]
  \centering
  \includegraphics[width=\textwidth]{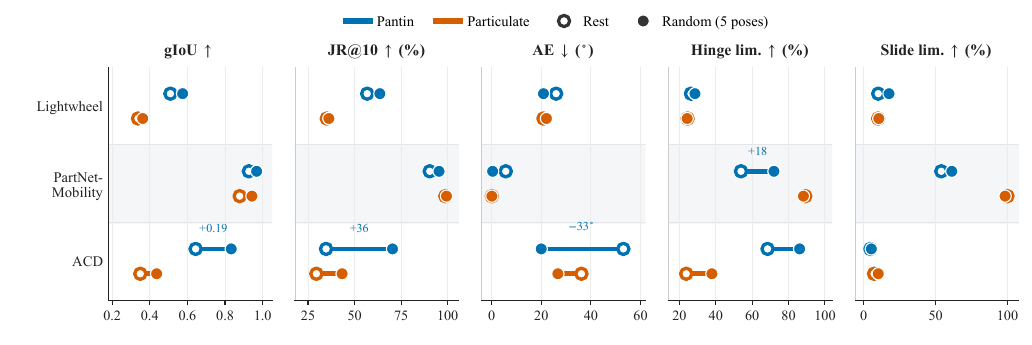}
  \caption{\textbf{Evaluation on random input poses.} Comparison of \paper (given $K$) and Particulate~\cite{li2026particulate} (predicting $K$) at rest ($\circ$) and averaged over five random poses per object ($\bullet$), evaluated on the same posed meshes. Random-pose mIoU tracks gIoU ($0.711$, $0.971$, and $0.887$ for \paper against $0.591$, $0.950$, and $0.595$ for Particulate on Lightwheel, PartNet-Mobility, and ACD).}
  \label{fig:random_poses}
\end{figure*}

While \Cref{tab:comparison} evaluates all methods at the rest pose, \paper can take any static pose as input. \Cref{fig:random_poses} compares \paper (given $K$) and Particulate~\cite{li2026particulate} (predicting $K$) on the same posed meshes, averaged over five random poses per object. Both methods improve on segmentation and joint recall away from rest, with the largest jump for \paper on ACD (gIoU rises from $0.644$ to $0.833$ and JR@10 doubles from $34.7$ to $70.4$). On PartNet-Mobility, \paper lowers AE to $0.4^\circ$, raises hinge limit recovery from $53.9\%$ to $72.0\%$, and narrows the JR@10 gap to Particulate, though Particulate stays ahead on both hinge and slide limits. Across random poses, \paper leads Particulate on every Lightwheel metric and on every ACD metric except slide limits.

\subsection{Multi-pose voting}
\label{sec:multipose}

Because \paper's features are consistent across articulations (\cref{ssec:additional-properties}), predictions can be fused whenever multiple poses of the same object are available. Given the rest pose $s_0$ and $N - 1$ additional poses sampled uniformly over each joint's range, we encode each pose independently and propagate the refined part labels of $s_0$ to the other poses via nearest-neighbor matching in feature space. Each pose then predicts its own joints and relative limits (\cref{sec:joint_readout}), which are aggregated by majority voting on the static part and joint types, averaging sign-aligned axis directions, and taking the median axis points and pose-code-shifted limits.

\begin{figure}[t]
  \centering
  \includegraphics[width=\linewidth]{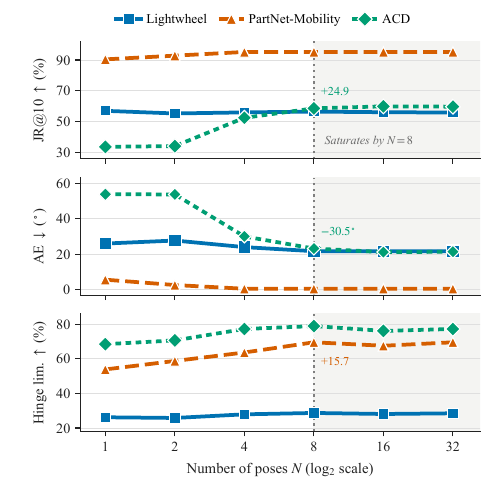}
  \caption{\textbf{Multi-pose voting.} \paper reads $N$ poses of each object, keeps the parts from the rest pose, and votes the joints and limits across poses. Hinge lim.\ is the share of hinges whose limits are recovered (\%). Shaded region marks $N \geq 8$, where gains largely saturate.}
  \label{fig:multipose}
\end{figure}

\Cref{fig:multipose} shows that most gains saturate by $N = 8$ poses. On PartNet-Mobility, JR@10 rises from $90.4$ to $95.2$, with AE dropping to $0.6^\circ$, and hinge limit recovery improves from $53.9\%$ to $69.6\%$. On ACD, JR@10 nearly doubles from $33.8$ to $60.0$ at $N = 16$, and hinge limit recovery increases from $68.5\%$ to $79.0\%$ at $N = 8$. On Lightwheel, voting lowers mean AE from $26.0^\circ$ to $21.6^\circ$ while keeping JR@10 steady around $56$--$57$, as consensus voting occasionally drops weak moving parts detected at rest.

\subsection{Inference cost}
\label{sec:pareto}

\begin{figure}[t]
  \centering
  \includegraphics[width=\linewidth]{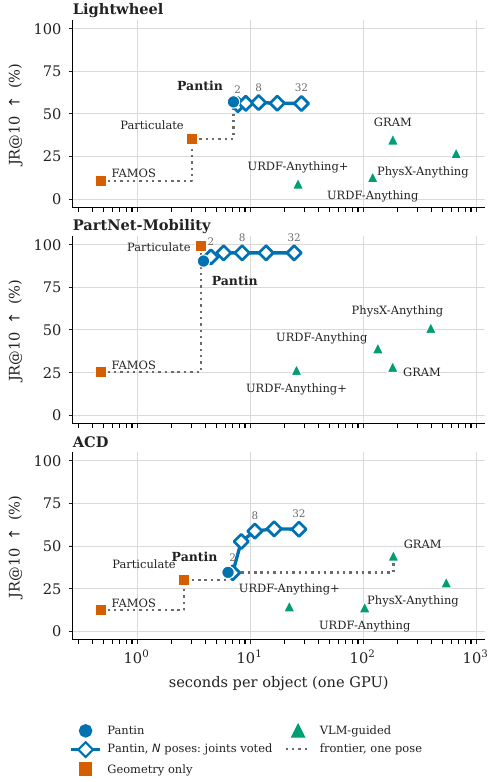}
  \caption{\textbf{Joint recall against inference cost.} Each point shows one open-source method from \Cref{tab:comparison} at rest pose, with the dotted curve tracing the single-pose frontier and the blue curve showing \paper with multi-pose voting (\cref{sec:multipose}) over $N = 2, 4, 8, 16, 32$ poses. All timings are wall-clock seconds per object on a single NVIDIA H100 NVL GPU (one process per GPU, excluding model loading), except FAMOS (measured on an A40 at $0.48$\,s). GRAM includes external MLLM API latency.}
  \label{fig:pareto}
\end{figure}

\Cref{fig:pareto} plots JR@10 against per-object runtime on a single NVIDIA H100 NVL GPU for all open-source methods in \Cref{tab:comparison}, together with \paper's multi-pose voting curve (\cref{sec:multipose}). From a single rest pose, \paper runs in $7.1$\,s per object on Lightwheel ($3.9$\,s on PartNet-Mobility and $6.4$\,s on ACD), with most of the time spent in CPU clustering and refinement. This is $4\times$ to $93\times$ faster than \textit{VLM-guided} baselines on Lightwheel ($26$ to $664$\,s) at higher accuracy. On Lightwheel and ACD, single-pose \paper sits on the Pareto frontier, and multi-pose voting surpasses every baseline on ACD within $8$--$16$\,s per object ($N = 4$--$16$). On PartNet-Mobility, Particulate remains ahead at a comparable runtime ($3.7$\,s).

\subsection{Part clustering without a known part count}
\label{sec:kfree}

While \paper takes the part count $K$ as input (\cref{ssec:deriving-kinematics}), we also evaluate $K$-free clustering readouts while keeping the same refinement and joint rules (\cref{sec:label_refinement,sec:joint_readout}): (1) selecting $K \in [2, 16]$ by maximizing the cosine silhouette score (parameter-free), (2) over-clustering into $16$ parts and greedily merging the closest centroid pairs down to a cosine similarity of $0.5$ (chosen on held-out Artiverse objects), and (3) running HDBSCAN on a $10{,}000$-point PCA projection of the unit features ($1\%$ minimum cluster size, merge threshold $\epsilon = 0.10$, chosen on a training subset) and assigning all points to the nearest recovered centroid.

As shown in \Cref{tab:kfree}, silhouette selection closely matches the $K$-given readout on PartNet-Mobility and recovers the exact part count on $96\%$ of objects, but undercounts small weak-twist parts such as knobs on Lightwheel. Cluster merging preserves Lightwheel segmentation and joint recall better, at the cost of over-segmenting ACD. HDBSCAN achieves the strongest $K$-free segmentation on ACD ($0.606$ gIoU) and closely matches silhouette on PartNet-Mobility ($95\%$ exact part count), though its $1\%$ minimum cluster size drops smaller parts on Lightwheel. Even without knowing $K$, \paper outperforms Particulate on segmentation and articulated gIoU on every benchmark under every $K$-free variant, by up to $+0.178$ gIoU and $+14.7$ JR@10 on Lightwheel (cluster merging) and $+0.261$ gIoU on ACD (HDBSCAN). The segmentation gains therefore do not depend on receiving the ground-truth part count.

\begin{table}[t]
  \centering
  \small
  \setlength{\tabcolsep}{2.5pt}
  \resizebox{\linewidth}{!}{%
  \begin{tabular}{l|ccc|ccc|ccc}
    \toprule
    & \multicolumn{3}{c|}{PartNet-Mobility} & \multicolumn{3}{c|}{Lightwheel} & \multicolumn{3}{c}{ACD} \\
    \cmidrule(lr){2-4} \cmidrule(lr){5-7} \cmidrule(lr){8-10}
    Number of parts & gIoU$\uparrow$ & Art.$\uparrow$ & JR@10$\uparrow$ & gIoU$\uparrow$ & Art.$\uparrow$ & JR@10$\uparrow$ & gIoU$\uparrow$ & Art.$\uparrow$ & JR@10$\uparrow$ \\
    \midrule
    \rowcolor{gray!12}
    Given & 0.930 & 0.899 & 90.4 & 0.512 & 0.484 & 57.0 & 0.642 & 0.633 & 33.8 \\
    \midrule
    Silhouette & \textbf{0.921} & \textbf{0.890} & \underline{89.8} & \underline{0.444} & \underline{0.419} & \underline{40.7} & \underline{0.556} & \underline{0.549} & 28.6 \\
    Merge of 16 clusters & 0.896 & 0.865 & \underline{89.8} & \textbf{0.510} & \textbf{0.481} & \textbf{49.9} & 0.494 & 0.488 & \underline{29.3} \\
    HDBSCAN & \underline{0.919} & \underline{0.889} & \underline{89.8} & 0.368 & 0.345 & 32.3 & \textbf{0.606} & \textbf{0.598} & 28.6 \\
    \midrule
    \textit{Particulate~\cite{li2026particulate}, predicted} & \textit{0.880} & \textit{0.843} & \textit{\textbf{99.4}} & \textit{0.332} & \textit{0.305} & \textit{35.2} & \textit{0.345} & \textit{0.337} & \textit{\textbf{30.1}} \\
    \bottomrule
  \end{tabular}}
  \caption{\textbf{Part clustering without a known part count.} \paper evaluated with the true part count $K$ (top reference), silhouette-selected $K$, agglomerative merging of $16$ clusters, or HDBSCAN, followed by the same label refinement and joint readout rules.}
  \label{tab:kfree}
\end{table}

\subsection{Sensitivity to the number of parts}
\label{sec:k_sensitivity}

\begin{figure}[t]
  \centering
  \includegraphics[width=\linewidth]{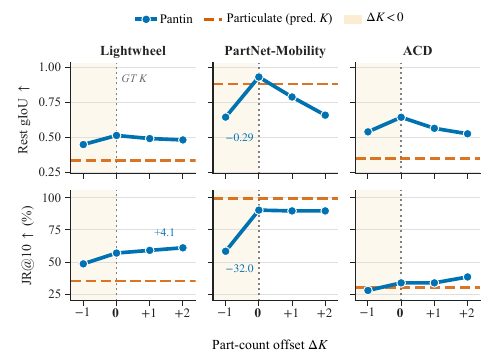}
  \caption{\textbf{Sensitivity to the number of parts.} \paper evaluated at rest pose when given $K + \Delta K$ parts ($\Delta K \in \{-1, 0, +1, +2\}$), compared against Particulate (which predicts $K$ itself). Two-part objects keep $2$ parts at $\Delta K = -1$.}
  \label{fig:k_sensitivity}
\end{figure}

Since \paper takes the part count $K$ as input (\cref{ssec:problem-definition}), \Cref{fig:k_sensitivity} evaluates its sensitivity when given an inaccurate count. Underestimating with $K - 1$ is the most damaging, as distinct parts are forced into a single cluster. Overestimating with $K + 1$ hurts segmentation less on every benchmark, and over-clustering ($K + 1$ or $K + 2$) raises JR@10 on Lightwheel (up to $61.1$) and ACD ($38.4$ at $K + 2$) by allowing smaller moving parts to form separate clusters. Even when $K$ is off by $\pm 1$, \paper stays ahead of Particulate on all Lightwheel metrics and on ACD segmentation and articulated gIoU, dipping slightly below on ACD JR@10 only at $K - 1$ ($27.9$ vs.\ $30.1$).

\subsection{Feature space structure and correspondence}
\label{sec:part_retrieval}

\paragraph{Hierarchical clustering.} To quantify the hierarchy illustrated in \Cref{fig:hierarchy_finger} (\cref{ssec:additional-properties}), we run $k$-means on $20{,}000$ rest-pose points for every test object with at least three parts, varying $K$ from $2$ up to the true part count. On every benchmark, $98.4$ to $99.1\%$ of points stay inside their parent cluster between $K$ and $K + 1$ (against $91.0$ to $95.8\%$ for PartField~\cite{liu2025partfield}), and at $K = 2$, \paper separates the static body from the moving parts for $86.1$ to $94.9\%$ of points (against $63$ to $72\%$ for PartField).

\tightpara{Part retrieval.} We also quantify the correspondence properties shown in \Cref{fig:cross_correspondence} on every benchmark. Given a query point on a rest-pose source object, we rank all surface points of a target shape by cosine similarity in feature space and measure the share of the corresponding target part $P$ retrieved among the top-$|P|$ points, averaged over $4{,}096$ queries per object, then over parts and objects.

\begin{figure}[!htbp]
\centering
\includegraphics[width=\linewidth]{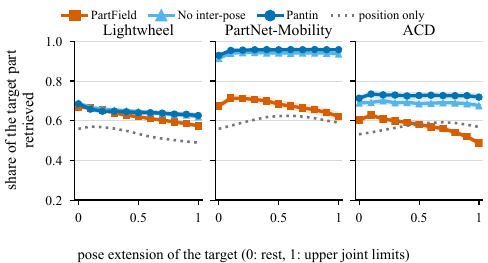}
\caption{\textbf{Part correspondence across poses.} Share of the target part retrieved among the top-$|P|$ points against target pose extension ($0$: rest, $1$: upper limits). Dotted: 3D position baseline. Bands: standard error over objects.}
\label{fig:part_retrieval_pose}
\end{figure}

\tightpara{Across poses.} In \Cref{fig:part_retrieval_pose}, the target is the same object with all joints opened from rest to their upper limits. \paper maintains nearly pose-invariant retrieval across all benchmarks, staying at $93$ to $96\%$ on PartNet-Mobility, $71$ to $73\%$ on ACD, and $63$ to $69\%$ on Lightwheel, whereas PartField degrades as joints open, dropping from $67\%$ to $62\%$ on PartNet-Mobility and from $60\%$ to $49\%$ on ACD.

\begin{figure}[!htbp]
\centering
\includegraphics[width=\linewidth]{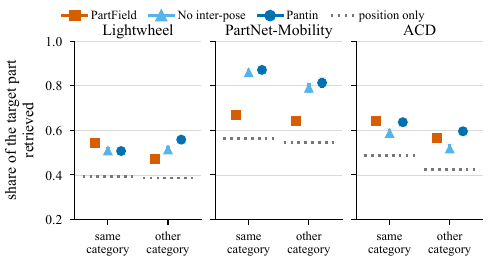}
\caption{\textbf{Part correspondence across objects.} Same measure as \Cref{fig:part_retrieval_pose}, with the target being another object: one of the same category, or one of another category that shares a part name with the source (\eg, door, drawer, knob, lid). The corresponding part is the part of the target with the same name. Dotted: 3D position baseline. Bars: standard error over objects.}
\label{fig:part_retrieval_category}
\end{figure}

\tightpara{Across objects and effect of inter-pose supervision.} In \Cref{fig:part_retrieval_category}, the target is another object from the same or a different category sharing a part name. Across categories, \paper outperforms PartField on Lightwheel ($56\%$ vs.\ $47\%$) and PartNet-Mobility ($81\%$ vs.\ $64\%$), while matching it on ACD. Within the same category, PartField remains competitive on unseen objects, slightly ahead on Lightwheel and tied on ACD, where geometric similarity alone is informative. In \Cref{fig:part_retrieval_pose,fig:part_retrieval_category}, removing the inter-pose loss (\emph{No inter-pose}) drops cross-category retrieval by $4$ points on Lightwheel, $2$ on PartNet-Mobility, and $8$ on ACD, and lowers cross-pose retrieval at the upper limits as well. Pairwise pose supervision therefore drives both invariances.

\subsection{Gaussian splats and AI-generated meshes}
\label{sec:splats}

\paragraph{Gaussian splats.} The captures in \Cref{fig:Gaussian-splats} come from PARIS~\cite{liu2023paris} and ArtGS~\cite{liu2025building}, consisting of a real indoor fridge scan and synthetic oven and drawer units with $K = 2$. Rather than operating on Gaussians directly, we back-project the depth maps of a single articulation state into a surface point cloud with camera-oriented normals, subsampled and normalized as in training. Without a mesh, only spatial coherence (\cref{sec:label_refinement}) refines the $k$-means labels. Each Gaussian then inherits the label of its nearest point and moves rigidly along the predicted joint. Unlike PARIS, which optimizes per scene from two observed states and only recovers the displacement between them, \paper predicts parts, joints, and motion limits in a single feed-forward pass from one static state.

\begin{table*}[t]
  \centering
  \small
  \setlength{\tabcolsep}{2.5pt}
  \resizebox{\textwidth}{!}{%
  \begin{tabular}{l|cccc|cccc|cccc}
    \toprule
    & \multicolumn{4}{c|}{PartNet-Mobility} & \multicolumn{4}{c|}{Lightwheel} & \multicolumn{4}{c}{ACD} \\
    \cmidrule(lr){2-5} \cmidrule(lr){6-9} \cmidrule(lr){10-13}
    Variant & gIoU$\uparrow$ & JR@10$\uparrow$ & Hin.$\uparrow$ & Sli.$\uparrow$ & gIoU$\uparrow$ & JR@10$\uparrow$ & Hin.$\uparrow$ & Sli.$\uparrow$ & gIoU$\uparrow$ & JR@10$\uparrow$ & Hin.$\uparrow$ & Sli.$\uparrow$ \\
    \midrule
    \rowcolor{gray!12}
    Full (\paper) & \underline{0.930} & \textbf{90.4} & \underline{53.9} & \underline{55.6} & \underline{0.510} & \textbf{57.1} & \textbf{26.0} & \underline{9.9} & \textbf{0.640} & \underline{34.5} & \textbf{68.5} & \textbf{4.7} \\
    No PartField init. & 0.880 & 82.5 & 52.0 & 42.9 & 0.314 & 44.9 & \underline{22.7} & 6.6 & 0.457 & 25.3 & \underline{57.5} & 2.5 \\
    No barrier shape term & \textbf{0.934} & 86.7 & 3.9 & 9.5 & \textbf{0.512} & \underline{54.5} & 3.3 & 6.4 & \underline{0.638} & 33.8 & 5.5 & 2.5 \\
    No Articraft (Particulate mix) & 0.919 & \underline{88.0} & \textbf{64.7} & \textbf{58.7} & 0.404 & 45.4 & 19.5 & \textbf{10.1} & 0.593 & \textbf{44.5} & 56.4 & 2.5 \\
    \midrule
    \textit{Particulate~\cite{li2026particulate}, predicted $K$} & \textit{0.880} & \textit{99.4} & \textit{89.2} & \textit{100.0} & \textit{0.332} & \textit{35.2} & \textit{24.5} & \textit{8.8} & \textit{0.345} & \textit{30.1} & \textit{24.9} & \textit{5.8} \\
    \bottomrule
  \end{tabular}}
  \caption{\textbf{Additional component and data ablations.} Removing PartField pretraining, the interior and exterior $d(u)$ barrier supervision (\cref{eq:range-loss}), or the Articraft training set from the full \paper pipeline at rest pose. Particulate~\cite{li2026particulate} is included for reference under the same training mix without Articraft. Hin.\ and Sli.\ report hinge and slide limit recovery (\%).}
  \label{tab:full_ablations}
\end{table*}

\begin{figure}[!htbp]
\centering
\includegraphics[width=\linewidth]{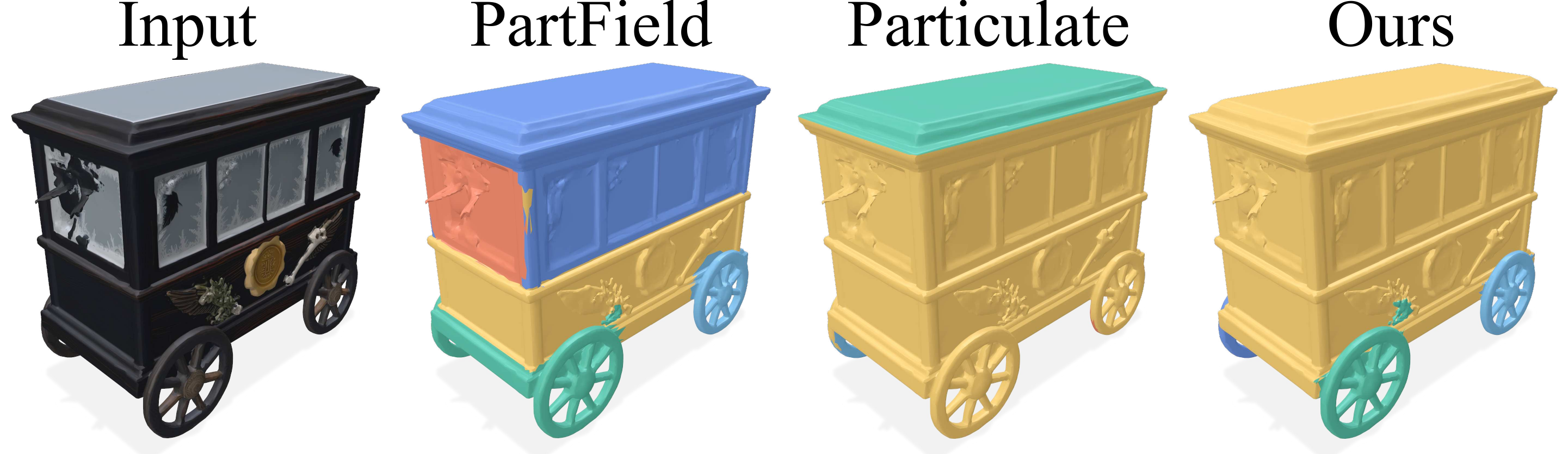}
\caption{\textbf{Qualitative comparison on an AI-generated mesh.} The cart is generated with Hunyuan3D 2.1~\cite{hunyuan3d2025hunyuan3d21}, evaluated with $K = 5$ for PartField and \paper, while Particulate predicts $K$ itself.}
\label{fig:ai_generated}
\end{figure}

\tightpara{AI-generated meshes.} \Cref{fig:ai_generated} compares \paper against PartField and Particulate on a $40{,}000$-face textured cart generated by Hunyuan3D 2.1~\cite{hunyuan3d2025hunyuan3d21}. We sample surface points with normals, run \paper with $K = 5$ and spatial coherence refinement (since the generated mesh is a single watertight component), and transfer labels to mesh faces by nearest neighbor. While PartField partitions the cart purely by geometry and Particulate splits the roof as a lid and merges the wheels into the body, \paper keeps the body static and isolates the four wheels.

\subsection{Additional qualitative results}
\label{sec:qualitative_gallery}

\begin{figure*}[!t]
\centering
\includegraphics[width=\linewidth]{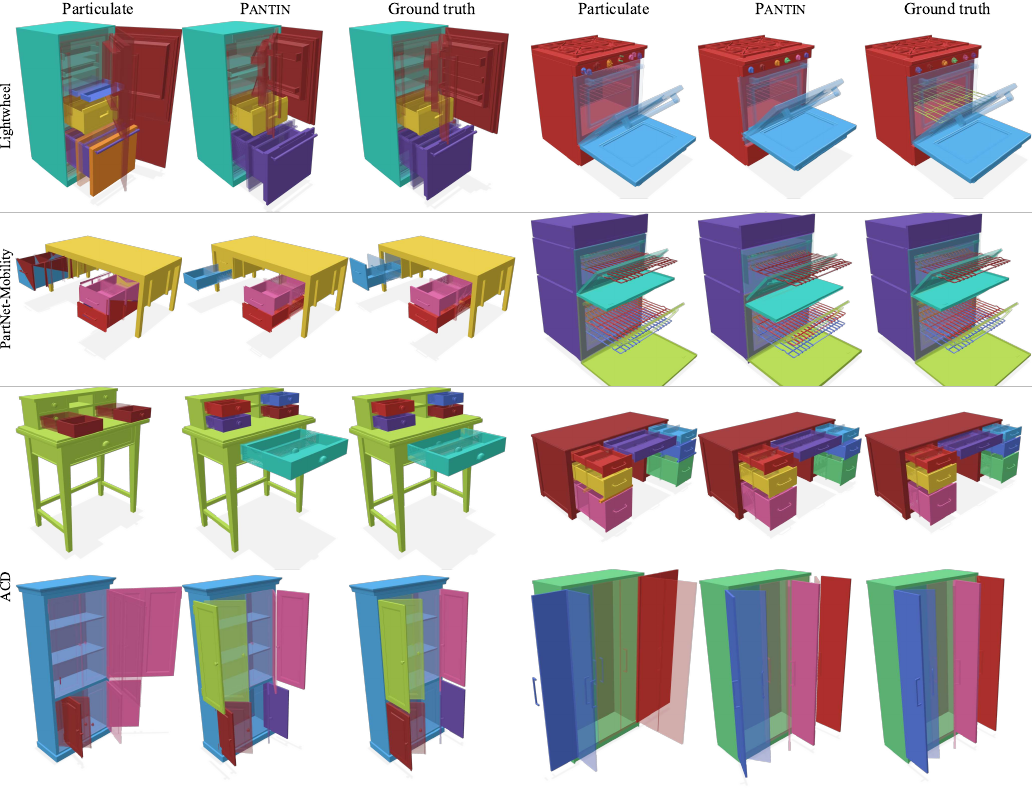}
\caption{\textbf{Qualitative results.} Objects from the three benchmarks. We compare \paper against Particulate and the ground truth.}
\label{fig:gallery}
\end{figure*}

\Cref{fig:gallery} provides additional side-by-side articulation comparisons between Particulate and \paper across PartNet-Mobility, Lightwheel, and ACD, showing each part articulated to its predicted upper limit.

\subsection{Failure cases}
\label{sec:failures}
 
\tightpara{Small moving parts.} Roughly half of Lightwheel's joints correspond to parts covering less than $1\%$ of the surface, such as knobs and buttons, where the twist field is weak and clustering often misses the part. Small parts account for $63\%$ of missed Lightwheel joints.

\tightpara{Objects with many parts.} Rest gIoU drops from $0.794$ for $3$-part Lightwheel objects to $0.362$ for $6$--$8$ parts, and on ACD from $0.775$ for $2$-part objects to $0.289$ for $9$ or more parts.

\begin{figure}[!htbp]
\centering
\includegraphics[width=\linewidth]{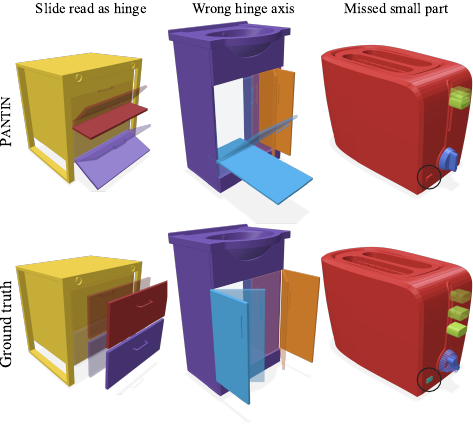}
\caption{\textbf{Failure cases.} \textit{Left}: Both drawers are predicted as hinges. \textit{Middle}: The left door is predicted as a hinge, but about the wrong axis. \textit{Right}: The button (circled) is not segmented.}
\label{fig:failure_cases}
\end{figure}

\tightpara{Slide--hinge confusion.} On ACD, $56\%$ of true slides are predicted as revolute, and $61\%$ even when fitting joints on ground-truth parts, so this ambiguity stems from the twist field rather than segmentation. \Cref{fig:failure_cases} illustrates drawer-as-hinge and missed-small-part errors alongside a perpendicular hinge-axis error (\textit{middle}).

\section{Further ablations}
\label{sec:ablations}

\subsection{Initialization, barrier supervision, and training data}
\label{sec:ablation_objective}

\Cref{tab:full_ablations} ablates PartField pretraining, the barrier shape loss, and the Articraft training set from the full \paper pipeline.

\tightpara{PartField initialization.} Training the encoder from scratch drops segmentation gIoU on every benchmark ($0.930$ to $0.880$ on PartNet-Mobility, $0.510$ to $0.314$ on Lightwheel, and $0.640$ to $0.457$ on ACD) and lowers JR@10 by $7.9$ to $12.2$ points across the three benchmarks. Pretraining on general 3D shapes therefore carries much of the cross-domain generalization.

\tightpara{Barrier shape supervision.} Keeping only the zero-at-limits term of \Cref{eq:range-loss} and removing the regression to $d(u)$ leaves parts and joints nearly unchanged, but collapses hinge limit recovery to $3.3$--$5.5\%$ on every benchmark and PartNet-Mobility slide recovery from $55.6\%$ to $9.5\%$. Without interior and exterior supervision, fewer parts cross zero at all ($36.0\%$ lower and $58.0\%$ upper roots found on PartNet-Mobility, against $99.5\%$ and $99.8\%$ with the full loss).

\tightpara{Training data.} Removing Articraft from Stage~1 training lowers Lightwheel gIoU from $0.510$ to $0.404$ and JR@10 from $57.1$ to $45.4$, and ACD gIoU from $0.640$ to $0.593$ (while raising ACD JR@10 to $44.5$). Even without Articraft, \paper stays clearly ahead of Particulate on Lightwheel ($0.404$ vs.\ $0.332$ gIoU, $45.4$ vs.\ $35.2$ JR@10) and ACD ($0.593$ vs.\ $0.345$ gIoU, $44.5$ vs.\ $30.1$ JR@10, and $56.4\%$ vs.\ $24.9\%$ hinge limit recovery).

\subsection{Latent flow on random poses}
\label{sec:ablation_flow}

We replace the neural ODE flow (\cref{eq:latent-flow}) by a linear path in latent space, $\hat{z}_i(u) = \hat{z}_i + u\, W \skew{3}{\hat}{\boldsymbol{\xi}}_i$, where $W$ is a learned linear map of the predicted twist, using the same Stage~1 encoder checkpoint and barrier architecture. While \Cref{tab:ablations} compares both at rest (where most joints sit at their lower limit and only the upper limit is probed), \Cref{tab:flow_ablation} evaluates them across five random poses per object, where both limits lie away from the input state. Across random poses, the flow recovers more hinge limits on every benchmark ($69.8\%$ vs.\ $66.7\%$ on PartNet-Mobility, $29.6\%$ vs.\ $27.8\%$ on Lightwheel, and $90.1\%$ vs.\ $78.3\%$ on ACD, $+4.2$ points overall), with similar segmentation and slide limits.

\begin{table}[!htbp]
  \centering
  \small
  \setlength{\tabcolsep}{2.5pt}
  \resizebox{\linewidth}{!}{%
  \begin{tabular}{l|ccc|ccc|ccc}
    \toprule
    & \multicolumn{3}{c|}{PartNet-Mobility} & \multicolumn{3}{c|}{Lightwheel} & \multicolumn{3}{c}{ACD} \\
    \cmidrule(lr){2-4} \cmidrule(lr){5-7} \cmidrule(lr){8-10}
    Latent motion & gIoU$\uparrow$ & Hin.$\uparrow$ & Sli.$\uparrow$ & gIoU$\uparrow$ & Hin.$\uparrow$ & Sli.$\uparrow$ & gIoU$\uparrow$ & Hin.$\uparrow$ & Sli.$\uparrow$ \\
    \midrule
    Linear path & \textbf{0.970} & 66.7 & \textbf{64.8} & 0.572 & 27.8 & 18.4 & \textbf{0.832} & 78.3 & \textbf{5.6} \\
    \rowcolor{gray!12}
    Flow (\paper) & 0.966 & \textbf{69.8} & 63.2 & \textbf{0.577} & \textbf{29.6} & \textbf{19.0} & \textbf{0.832} & \textbf{90.1} & 4.9 \\
    \bottomrule
  \end{tabular}}
  \caption{\textbf{Latent flow against a linear path on random poses.} Averaged over five random poses per object. Hin.\ and Sli.\ report hinge and slide limit recovery (\%).}
  \label{tab:flow_ablation}
\end{table}

\end{document}